\documentclass{article}
\usepackage{arxiv}
\usepackage[utf8]{inputenc}
\usepackage[T1]{fontenc}
\usepackage[numbers,sort&compress]{natbib}
\usepackage{amsmath,amssymb,amsfonts,mathtools,amsthm}
\usepackage{graphicx,booktabs,array,tabularx}
\usepackage{float}
\floatstyle{ruled}
\newfloat{algorithm}{tbp}{loa}
\floatname{algorithm}{Algorithm}
\usepackage{microtype,xcolor,url}
\usepackage[colorlinks=true,linkcolor=blue!50!black,citecolor=blue!50!black,urlcolor=blue!50!black]{hyperref}
\newtheorem{theorem}{Theorem}[section]
\newtheorem{lemma}[theorem]{Lemma}
\newtheorem{proposition}[theorem]{Proposition}
\newtheorem{corollary}[theorem]{Corollary}
\newtheorem{assumption}{Assumption}
\theoremstyle{definition}
\newtheorem{definition}[theorem]{Definition}
\theoremstyle{remark}
\newtheorem{remark}[theorem]{Remark}
\newenvironment{proofsketch}{\begin{proof}[Proof sketch]}{\end{proof}}

\newcommand{\E}{\mathbb{E}}
\newcommand{\R}{\mathbb{R}}
\newcommand{\X}{\mathcal X}
\newcommand{\BR}{\mathrm{BR}}
\newcommand{\Prob}{\mathbb{P}}

\DeclareMathOperator*{\argmax}{arg\,max}

\DeclareMathOperator{\Var}{Var}
\DeclareMathOperator{\Cov}{Cov}
\newcommand{\Matern}{Mat\'ern}
\newcommand{\PW}{PW-UCB}
\newcommand{\se}{\mathrm{SE}}
\newcommand{\mat}{\mathrm{Mat}}
\newcommand{\Nopt}{\mathcal A}          
\newcommand{\LT}{L_T}                   
\newcommand{\DT}{D_T}                   

\allowdisplaybreaks[1]
\renewcommand{\today}{December 7, 2026}
\title{Posterior-Width UCB: Nearly Tight Bayesian Cumulative Regret Bound via Sharp Exploration Coefficients}
\author{Yilin Zheng\\
National University of Singapore \\
Singapore}
\hypersetup{pdftitle={Sharp Posterior Widths and Bayesian Regret for Randomized GP-UCB},pdfsubject={Bayesian optimization and Gaussian processes}}
\begin{document}
\maketitle
\begin{abstract}
In Bayesian optimization, the Gaussian process upper confidence bound (GP-UCB) acquisition function explores through its exploration coefficient, the multiple of the posterior standard deviation that it adds to the posterior mean. Existing regret analyses calibrate this coefficient by union bounds, so that its square grows logarithmically in the number of rounds on continuous domains. We ask how large the coefficient has to be. We call the smallest nonnegative coefficient with which the upper confidence bound covers the objective over the whole domain the \emph{posterior width}, and show that its worst-case order over all designs with $n$ noisy observations is $\sqrt{\log\log n}$ for the squared exponential (SE) kernel. We then propose posterior-width UCB (PW-UCB), which draws its coefficient from the conditional law of the posterior width at the current history and has no tuning parameter. Via a localization argument in expectation, we show that PW-UCB attains a Bayesian cumulative regret of $O(\sqrt T\log\log T)$ for the SE kernel, matching the lower bound $\Omega(\sqrt T)$ up to the factor $\log\log T$. 
\end{abstract}
\section{Introduction}\label{sec:intro}

Bayesian optimization (BO) is a widely used approach to maximizing an expensive black-box objective function through sequential noisy evaluations \citep{shahriari2016,frazier2018}. BO models the objective by a Gaussian process (GP) and, in each round, selects the next query by maximizing an acquisition function that is computed from the posterior distribution given the previous observations. We consider the Bayesian setting, in which the objective is a sample path of a GP with a known kernel \citep{srinivas2010gaussian}. Several performance metrics have been used to evaluate acquisition functions in this setting. One of the most widely used is the Bayesian cumulative regret (BCR) \citep{russo2014learning,takeno2023randomized,takeno2024pims,takeno2025regret}. The BCR is the expected sum of the gaps between the maximum of the objective and its values at the queries. Following this convention, we also adopt the BCR as the performance metric in this work.

The GP upper confidence bound (GP-UCB) \citep{srinivas2010gaussian} is one of the most widely studied acquisition functions in this setting. In round $t$, its formulation is the upper confidence bound (UCB)
\[
  \mu_{t-1}(x)+Q_t\,\sigma_{t-1}(x),
\]
where $\mu_{t-1}$ and $\sigma_{t-1}$ are the GP posterior mean and the posterior standard deviation given the observations up to round $t-1$, and $Q_t\ge0$ is the exploration coefficient. The next query is a maximizer of the UCB. The coefficient $Q_t$ thus determines how much posterior mean the query gives up in exchange for posterior uncertainty, and it is the only quantity of GP-UCB that has to be specified. In the classical analysis of \citet{srinivas2010gaussian}, the coefficient is chosen by a union bound over the points of the domain and the rounds, so that the UCB dominates the objective everywhere with high probability. The squared coefficient thus grows as $\log(|\X|t)$ on a finite domain $\X$, and as $\log t$ on a continuous domain, where the union bound is taken over discretizations refined over the rounds. More recently, randomized variants draw the coefficient from a prescribed distribution \citep{berk2020randomised,takeno2023randomized} and only require that the maximum of the UCB dominate that of the objective in expectation \citep{takeno2023randomized}. We call this property expected optimism. For the improved randomized GP-UCB (IRGP-UCB), this removes the growth over the rounds on finite domains, but the distribution is still calibrated by the cardinality of the domain, and the squared coefficient again grows as $\log t$ on continuous domains \citep{takeno2025regret}.

These coefficients in prior works are known to be too large in practice, where they are commonly replaced by smaller heuristic choices \citep{takeno2023randomized,takeno2025regret}. Such choices come without a theoretical guarantee. For instance, GP-UCB with a constant coefficient can incur a BCR that grows linearly, whatever the value of the constant \citep[Theorem~4.6]{takeno2025regret}. This gap between the coefficients that the analyses prescribe and the coefficients that perform well motivates the central question of this paper: \emph{How large does the exploration coefficient of GP-UCB have to be, and what BCR does GP-UCB attain with a coefficient of this size?}

\begin{figure}[tb]
\centering
\includegraphics[width=\linewidth]{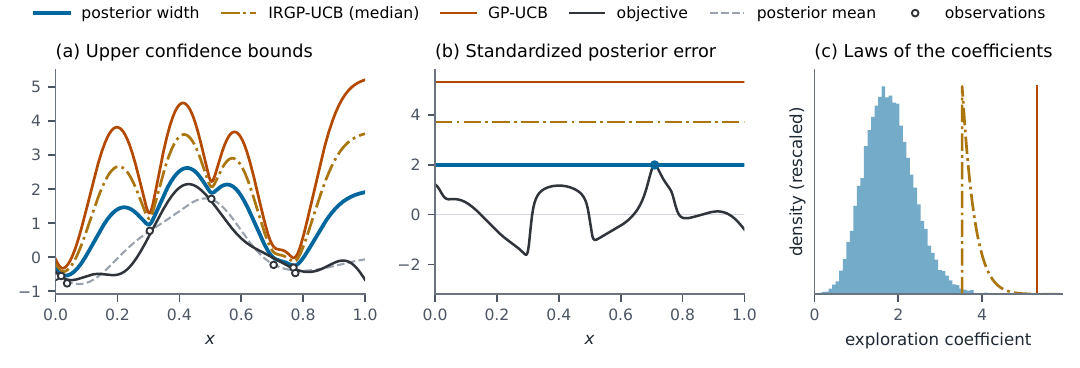}
\caption{Posterior width and union-bound coefficients (Appendix~\ref{app:exp}) for an SE prior with length scale $0.1$ on a grid of $1{,}000$ points in $[0,1]$, given eight observations with noise standard deviation $0.1$. (a) UCBs with the posterior width of the objective, the median coefficient of IRGP-UCB, and the coefficient of classical GP-UCB. (b) The standardized posterior error, whose maximum is the posterior width. (c) Distributions of the posterior width ($20{,}000$ posterior draws) and of the coefficient of IRGP-UCB, and the coefficient of classical GP-UCB. On a grid of $4{,}000$ points, the latter two increase to $4.07$ and $5.57$, while the mean posterior width stays at $1.80$.}
\label{fig:motivation}
\end{figure}

Theoretically, prior works \citep{srinivas2010gaussian,takeno2023randomized,takeno2025regret} calibrate the coefficient through union bounds. A union bound treats the posterior errors at the candidate points as if they were unrelated, and thus accounts for neither the kernel nor the observed points. We refer to the observed points as the design. We instead start from what the coefficient has to achieve. We call $(f-\mu_{t-1})/\sigma_{t-1}$ the standardized posterior error. For the UCB to cover the objective $f$ over the whole domain, the coefficient must be at least the standardized posterior error at every point. The smallest nonnegative coefficient with this property is the positive part of the maximum of the standardized posterior error, and we call it the posterior width. Since the standardized posterior error has unit variance at every point, the size of the posterior width depends only on its correlation structure, which is determined by the kernel and the design. Figure~\ref{fig:motivation} illustrates this in one dimension. For a squared exponential (SE) prior on a grid of $1{,}000$ points, the posterior width exceeds $3.4$ with a probability of less than $1\%$, whereas the coefficient of IRGP-UCB is at least $3.5$ and that of classical GP-UCB is $5.3$. Refining the grid increases the latter two coefficients without bound but leaves the law of the posterior width essentially unchanged.

We first determine how large the posterior width can be on $[0,1]^d$ under noisy observations. To this end, we take the largest conditional expectation of the posterior width over all designs with $n$ observations and call it the worst-case posterior width. For the SE kernel, it is of order $\sqrt{\log\log n}$, with matching upper and lower bounds. The growth of the squared coefficient as $\log t$ is therefore an artifact of the union bound, and the order $\log\log t$ suffices. At a fixed coverage, the same order also governs the smallest deterministic coefficient of a simultaneous upper posterior band, as used by classical GP-UCB. For every \Matern{} kernel, in contrast, the order is $\sqrt{\log n}$, so that a squared coefficient of order $\log t$ is unavoidable if the coefficient is to be valid for every design. We therefore focus on the SE kernel in this work. Even for this kernel, the posterior width is of constant order when the observations concentrate in a ball whose radius decreases polynomially in $n$. The coefficient that is necessary thus depends on the history.

This suggests calibrating the coefficient at the current history instead of for the worst case. Consequently, we propose posterior-width UCB (\PW{}). In each round, \PW{} draws one sample path of the posterior error and uses its posterior width as the exploration coefficient. For every draw, the resulting UCB dominates the corresponding posterior sample of the objective, so that \PW{} satisfies expected optimism at every history without a tuning parameter. By the worst-case order above, its coefficient in round $t$ is at most of order $\sqrt{\log\log t}$ in conditional expectation at every history, whereas the coefficients of classical GP-UCB and IRGP-UCB are of order $\sqrt{\log t}$ on continuous domains. On finite domains, its coefficient is stochastically dominated by that of IRGP-UCB.

The small coefficient of \PW{} does not by itself guarantee a small regret, which leads to the second part of our central question. For a UCB-type acquisition function, the BCR is bounded by the expected sum of $Q_t\,\sigma_{t-1}(X_t)$ over the rounds, which involves the posterior standard deviations at the queries as well as the coefficients. We formulate two conditions on the coefficients under which the BCR can be bounded through their moments, and we verify them for \PW{}, classical GP-UCB, and IRGP-UCB. It then remains to control the posterior standard deviations at the queries. The classical argument bounds the sum of their squares by the maximum information gain $\gamma_T$ of the whole domain \citep{srinivas2010gaussian}, which is loose because queries with small regret concentrate around the maximizers of the objective. Recent analyses of GP-UCB \citep{iwazaki2025} and GP Thompson sampling \citep{takenoiwazaki2026} exploit this concentration, but their bounds of order $\sqrt T$ up to logarithmic factors hold only with high prior probability and do not imply bounds on the BCR.

To obtain bounds on the BCR, we exploit the same concentration through a localization argument that works directly in expectation over the prior. Its first step makes this concentration quantitative and bounds the expected number of grid cells of side $\sqrt\delta$ that contain a point whose gap is of order $\delta$. This number is bounded uniformly in $\delta$ in every fixed dimension, so that $\gamma_T$ can be replaced by the information gain of a single cell, which is of order $\log T$. The second step removes most of this logarithm. The queries in such a cell nearly repeat the evaluation of the common level of the objective on the cell. The posterior standard deviation of this level decays as the inverse square root of the number of visits, so that these standard deviations sum without a logarithmic factor. The remaining uncertainty about the spatial variation of the objective within the cell contributes only a factor of order $\log\log T$.

As a result, \PW{} attains a BCR of $O(\sqrt T\log\log T)$ for the SE kernel. For classical GP-UCB and IRGP-UCB, which satisfy the same two conditions, the argument gives $O(\sqrt{T\log T\log\log T})$, which improves the available BCR bounds of $O(\sqrt{T\gamma_T\log T})$. The remaining factor of order $\sqrt{\log T/\log\log T}$ between these bounds and that of \PW{} is the gain due to the posterior width. Under the same prior, the binary testing argument of \citet{scarlett2018} and \citet[Proposition~1]{shekhar2021} gives a lower bound of $\Omega(\sqrt T)$ for every acquisition function, so that the BCR of \PW{} is optimal up to the factor $\log\log T$. For \Matern{} kernels with smoothness $\nu>2$, the localization gives $O(\sqrt{T\log T\log\log T})$ for all three acquisition functions, without a gain from the posterior width.

Our contributions are summarized as follows:
\begin{enumerate}
\renewcommand{\labelenumi}{\arabic{enumi}).}
\item \textbf{Sharp orders of the posterior width.} We identify the posterior width as the smallest nonnegative coefficient with which a UCB covers the objective over the whole domain. For the SE kernel, we show that its worst-case order over all designs with $n$ noisy observations is $\sqrt{\log\log n}$, with matching upper and lower bounds, and that the same order governs the smallest deterministic coefficient of a simultaneous upper posterior band at a fixed coverage. For every \Matern{} kernel, this order is $\sqrt{\log n}$. For the SE kernel, the posterior width is of constant order when the design concentrates in a small ball (Section~\ref{sec:width}).

\item \textbf{Posterior-width UCB.} We propose \PW{}, which draws its coefficient from the conditional law of the posterior width at the current history. It satisfies expected optimism by construction and has no tuning parameter. Its coefficient is at most of order $\sqrt{\log\log t}$ in conditional expectation at every history, compared with $\sqrt{\log t}$ for classical GP-UCB and IRGP-UCB on continuous domains, and on finite domains it is stochastically dominated by that of IRGP-UCB (Section~\ref{sec:coef}).

\item \textbf{Bayesian cumulative regret through localization.} We formulate two conditions under which the BCR of a UCB-type acquisition function can be bounded through the moments of its coefficients, and we verify them for \PW{}, classical GP-UCB, and IRGP-UCB. A localization argument in expectation bounds the expected number of grid cells that contain near-optimal points and separates the uncertainty about the common level of the objective on each cell from the uncertainty about its spatial variation. It yields BCR bounds of $O(\sqrt T\log\log T)$ for \PW{} and $O(\sqrt{T\log T\log\log T})$ for classical GP-UCB and IRGP-UCB under the SE kernel. Together with a lower bound of $\Omega(\sqrt T)$ for every acquisition function, the bound for \PW{} is optimal up to the factor $\log\log T$. For \Matern{} kernels with $\nu>2$, the same argument gives $O(\sqrt{T\log T\log\log T})$ for all three acquisition functions (Section~\ref{sec:regret}).
\end{enumerate}
The remainder of the paper is organized as follows. Section~\ref{sec:background} introduces the setting and the existing exploration coefficients of GP-UCB. Section~\ref{sec:width} determines the orders of the posterior width. Section~\ref{sec:coef} proposes \PW{} and compares the size of its coefficient with those of the existing ones. Section~\ref{sec:regret} reduces the BCR to the moments of the coefficients, develops the localization argument, and proves the upper and lower bounds. Section~\ref{sec:exp} complements the theory with numerical experiments. Section~\ref{sec:conclusion} concludes, and all proofs are given in the appendices.

\subsection{Related Work}\label{sec:related}

\paragraph{Uniform error bounds for GP posteriors.}
Several results connect the geometry of a GP to uniform prediction. \citet{tuowang2022} constructed sequential kriging error bands for noiseless interpolation with an additional pointwise logarithmic weight, and \citet{tuowang2020} gave design-dependent rates for the unstandardized maximum interpolation error of \Matern{} processes. Chaining has been used to design acquisition functions with spatially varying exploration bonuses \citep{contal2015}. Our result differs from these works in three respects: it concerns the exact posterior under noisy observations, the error is normalized by the pointwise posterior standard deviation, and the bounds are sharp in the worst case over all designs.

\paragraph{Exploration coefficients of GP-UCB.}
For classical GP-UCB, \citet[Theorem~B.1(ii)]{takeno2023randomized} give a BCR bound of $O(\sqrt{T\gamma_T\log T})$ on continuous domains. IRGP-UCB attains a BCR of $O(\sqrt{T\gamma_T\log|\X|})$ on a finite domain $\X$ without increasing the coefficient over the rounds, and of $O(\sqrt{T\gamma_T\log T})$ on continuous domains \citep[Theorems~4.1 and~4.2]{takeno2025regret}. For both acquisition functions, the coefficient is calibrated through the cardinality of the domain or of its discretization. In contrast, \PW{} draws the coefficient from the conditional law of the posterior width, which accounts for the correlation among the candidate points, and our analysis determines the order of this width.

\begin{table}[H]\centering\small
\caption{Cumulative regret bounds on the continuous domain $[0,1]^d$ under a GP prior with the SE kernel and noisy observations, for a fixed dimension $d$. The type ``expected'' refers to the BCR. The first row uses $\gamma_T=O(\log^{d+1}T)$ \citep{srinivas2010gaussian}. The high-probability bounds hold on an event of high prior probability and do not bound the BCR.}\label{tab:rates}
\begin{tabular}{@{}llll@{}}\toprule
Acquisition function & Reference & Type & Bound\\\midrule
GP-UCB, IRGP-UCB & \citep{takeno2023randomized,takeno2025regret} & expected & $O(\sqrt{T\log^{d+2}T})$\\
GP-UCB & \citep{iwazaki2025} & high probability & $O(\sqrt T\log T)$\\
Elimination method, $d=1$ & \citep{scarlett2018} & high probability & $O(\sqrt{T\log T})$\\\midrule
GP-UCB, IRGP-UCB & Theorem~\ref{thm:gradient-local} & expected & $O(\sqrt{T\log T\log\log T})$\\
\PW{} & Theorem~\ref{thm:gradient-local} & expected & $O(\sqrt T\log\log T)$\\
Every acquisition function & \citep{scarlett2018,shekhar2021}, Theorem~\ref{thm:lower} & expected & $\Omega(\sqrt T)$\\\bottomrule
\end{tabular}
\end{table}

\paragraph{Near-optimal sets and local information gain.}
Near-optimal sets enter the adaptive discretization analysis of \citet{shekhar2018} and the optimization of Brownian paths \citep{grill2018,wang2022brownian}. For smooth GPs in dimension one, \citet{scarlett2018} proved a lower bound of $\Omega(\sqrt T)$ on the BCR and analyzed an elimination method that repeatedly samples and eliminates grid points, whose cumulative regret, averaged over the observation noise, is $O(\sqrt{T\log T})$ on an event of high prior probability. \citet[Proposition~1]{shekhar2021} extended the binary testing argument behind this lower bound to dimension $d$. For GP-UCB, \citet[Theorem~3]{iwazaki2025} controlled the information gain in the regions that the queries visit and obtained a high-probability regret bound of $O(\sqrt T\log T)$ for the SE kernel, together with a bound of order $\sqrt T$ up to logarithmic factors for sufficiently smooth \Matern{} kernels. \citet{takenoiwazaki2026} obtained the same rates for GP Thompson sampling. These analyses work on an event of high prior probability on which the sample path has a favorable geometry around its maximizer, whereas we average the occupancy of the near-optimal set under the prior and obtain bounds on the BCR. Table~\ref{tab:rates} compares these results with ours. A related result of \citet{ota2026} bounds the second moment of the canonical diameter of the near-maximizer set of a GP. It implies our occupancy bound in dimensions one and two, while the proof in Section~\ref{sec:regret} covers all fixed dimensions and all faces of the cube.

\section{Background}\label{sec:background}

This section introduces the problem setting, the GP posterior, the kernels considered in this paper, and GP-UCB with its existing exploration coefficients.

\subsection{Problem Setting}\label{sec:setting}
Let $\X=[0,1]^d$ with a fixed dimension $d\ge1$, and let $f:\X\to\R$ be the unknown objective. In round $t=1,\ldots,T$, an acquisition function selects a query $X_t\in\X$, and we observe
\[
  Y_t=f(X_t)+\varepsilon_t ,
\]
where the noise variables $\varepsilon_1,\varepsilon_2,\ldots$ are independent of $f$ and of each other. The \emph{history} $H_{t-1}$ before round $t$ consists of the previous queries, the previous observations, and the internal randomness that the acquisition function has used so far. An acquisition function may depend on the whole history and on a fresh random seed in each round. These seeds are independent across rounds and independent of the objective and the observation-noise sequence. Every rule that selects the queries sequentially can be written in this form, so that statements for every acquisition function hold for every such rule. We call the sequence of queries contained in a history its \emph{design}. The same point may be queried more than once.

\begin{assumption}[Bayesian model]\label{ass:model}
The objective $f$ is a sample path of a zero-mean GP on $\X$ with kernel $k$, where $k$ is either an SE kernel or a \Matern{} kernel as defined in Section~\ref{sec:kernels}, with known and fixed parameters and $k(x,x)=1$ for all $x\in\X$. The noise variables are independent $N(0,\lambda)$ random variables with a known variance $\lambda>0$.
\end{assumption}

Let $f^\star=\max_{x\in\X}f(x)$. We measure the performance of an acquisition function by its Bayesian cumulative regret
\begin{equation}\label{eq:bcr}
  \BR_T=\E\sum_{t=1}^T\bigl[f^\star-f(X_t)\bigr],
\end{equation}
where the expectation is taken with respect to the prior of $f$, the observation noise, and the internal randomness of the acquisition function.

\subsection{GP Posterior}\label{sec:posterior}
Consider a realized history $H$ with design $x_{1:n}=(x_1,\ldots,x_n)$ and observations $y_{1:n}=(y_1,\ldots,y_n)^\top$. Let $K_n=[k(x_i,x_j)]_{i,j=1}^n$ and $k_n(x)=(k(x_1,x),\ldots,k(x_n,x))^\top$. Conditionally on $H$, the objective is a GP with mean, covariance, and standard deviation \citep{rasmussen2006}
\begin{equation}\label{eq:posterior}
\begin{aligned}
  \mu_H(x)&=k_n(x)^\top(K_n+\lambda I_n)^{-1}y_{1:n},\\
  k_H(x,x')&=k(x,x')-k_n(x)^\top(K_n+\lambda I_n)^{-1}k_n(x'),\qquad \sigma_H(x)=\sqrt{k_H(x,x)} .
\end{aligned}
\end{equation}
The posterior covariance $k_H$, and hence $\sigma_H$, depends on the history only through its design. We write $\mu_{t-1}$, $k_{t-1}$, and $\sigma_{t-1}$ for the posterior quantities at the random history $H_{t-1}$, and
\[
  v_t=\sigma_{t-1}(X_t)
\]
for the posterior standard deviation at the query of round $t$. Throughout the paper, we use continuous versions of all processes on the compact domain and resolve ties by fixed measurable selections of the optimizers.

Two properties of the posterior variance are used repeatedly. Let $s_n^2=\lambda/(\lambda+n)$, let $C_\lambda=2/\log(1+\lambda^{-1})$, and let
\[
  \gamma_T=\frac12\sup_{x_{1:T}\in\X^T}\log\det\bigl(I_T+\lambda^{-1}K_T\bigr)
\]
denote the maximum information gain \citep{srinivas2010gaussian}. For every history $H$ with $n$ observations and every acquisition function,
\begin{equation}\label{eq:variance}
     s_n^2\le \sigma_H^2(x)\le1\quad\text{for all }x\in\X,
     \qquad\qquad \sum_{t=1}^T v_t^2\le C_\lambda \gamma_T .
\end{equation}
The first property holds because, in a feature space of the kernel, the posterior covariance operator has all its eigenvalues in $[s_n^2,1]$ (Appendix~\ref{aw:cov}). In particular, noisy observations never reduce the posterior variance to zero, which makes the standardization in Section~\ref{sec:width} well defined at every history. The second property follows from the sequential formula for the determinant and the inequality $\log(1+u/\lambda)\ge u\log(1+1/\lambda)$ for $0\le u\le1$ \citep{srinivas2010gaussian}.

\subsection{Kernels}\label{sec:kernels}
The SE kernel with length scales $\ell_1,\ldots,\ell_d>0$ is
\[
  k(x,y)=\exp\Bigl\{-\frac12\sum_{j=1}^d\frac{(x_j-y_j)^2}{\ell_j^2}\Bigr\}.
\]
A \Matern{} kernel with smoothness $\nu>0$ and length scale $\ell>0$ is the stationary kernel $k(x,y)=\int_{\R^d}e^{i\omega^\top(x-y)}S(\omega)\,d\omega$ whose spectral density $S(\omega)$ is proportional to $(2\nu/\ell^2+\|\omega\|^2)^{-\nu-d/2}$. A fixed nonsingular linear rescaling of the coordinates is allowed for both kernels. The spectral density of the SE kernel is Gaussian, whereas that of a \Matern{} kernel decays polynomially. This difference is the source of the separation between the two kernels in Section~\ref{sec:width}. Our main results concern the SE kernel. \Matern{} kernels serve as a contrast in Section~\ref{sec:width} and are discussed in Section~\ref{sec:matern}. The maximum information gain satisfies $\gamma_T=O(\log^{d+1}T)$ for the SE kernel and $\gamma_T=\widetilde O(T^{d/(2\nu+d)})$ for \Matern{} kernels \citep{srinivas2010gaussian,vakili2021information}.

\subsection{GP-UCB and Its Exploration Coefficients}\label{sec:ucb}
A \emph{UCB-type acquisition function} queries, in each round $t$, a maximizer $X_t$ of the UCB $\mu_{t-1}+Q_t\,\sigma_{t-1}$ for a nonnegative \emph{exploration coefficient} $Q_t$, which may be random and which, given $H_{t-1}$, is independent of $f$. For a history $H$ and a real coefficient $b$, let
\[
  U_H(b)=\max_{x\in\X}\{\mu_H(x)+b\,\sigma_H(x)\}.
\]
A UCB-type acquisition function satisfies \emph{expected optimism} if the maximum of its UCB dominates the maximum of the objective in conditional expectation \citep{takeno2023randomized}, that is, if
\[
  \E[f^\star\mid H_{t-1}]\le\E[U_{H_{t-1}}(Q_t)\mid H_{t-1}]
\]
at every history $H_{t-1}$.

We consider two UCB-type acquisition functions whose coefficients are prescribed in advance by a \emph{schedule} and for which BCR bounds on continuous domains are available. Both are defined for priors whose sample paths have partial derivatives with Gaussian tails, in the sense that $\Prob(\sup_{x\in\X}|\partial_jf(x)|>u)\le a_\partial\exp[-(u/b_\partial)^2]$ for all $j\le d$ and $u>0$ with constants $a_\partial\ge1$ and $b_\partial>0$. The SE kernel has this property (Appendix~\ref{ac:moments}), and we take $b_\partial$ so large that the constants $\bar m_\eta$ and $\bar m$ below are at least two. For a failure probability $\eta\in(0,1)$, classical GP-UCB \citep[Theorem~2]{srinivas2010gaussian} uses the deterministic schedule
\begin{equation}\label{eq:ucb-schedule}
 Q_t=\Bigl[2\log\Bigl(\frac{2\pi^2t^2}{3\eta}\Bigr)+2d\log\bigl(\bar m_\eta t^2\bigr)\Bigr]^{1/2},
 \qquad \bar m_\eta=d\,b_\partial\sqrt{\log(4d\,a_\partial/\eta)},
\end{equation}
and IRGP-UCB \citep[Theorem~4.2]{takeno2025regret} uses the randomized schedule
\begin{equation}\label{eq:irgp-schedule}
 Q_t=\bigl[2d\log\bigl(\bar m\,t^2\bigr)-2\log2+2E_t\bigr]^{1/2},
 \qquad \bar m=d\,b_\partial\bigl(\sqrt{\log(d\,a_\partial)}+\sqrt\pi/2\bigr),
\end{equation}
where $E_t$ is a unit exponential random variable that is drawn afresh in every round. In both cases, the squared coefficient is of order $\log t$.

\paragraph{Notation.}
We write $a_+=\max(a,0)$, and $\Phi$ and $\varphi$ denote the standard normal distribution function and density. For positive sequences, $a_n\asymp b_n$ means that $a_n/b_n$ is bounded above and below by positive constants for all sufficiently large $n$, and $\widetilde O(\cdot)$ hides polylogarithmic factors. All constants, including those in $O(\cdot)$, $\Omega(\cdot)$, and $\asymp$, may depend on $d$, the kernel parameters, and $\lambda$, but not on $n$, $T$, the history, or the acquisition function unless stated otherwise.

\section{Sharp Orders of the Posterior Width}\label{sec:width}

This section addresses the first part of our proposed question, namely how large the exploration coefficient has to be. We define the posterior width and determine its worst-case order over all designs. For the SE kernel, this order is $\sqrt{\log\log n}$, whereas it is $\sqrt{\log n}$ for \Matern{} kernels. We then derive the order of the smallest coefficient of a simultaneous upper posterior band, and we show that, for the SE kernel, the posterior width is of constant order when the design concentrates in a small ball.

\subsection{Posterior Width}\label{sec:wdef}
Fix a history $H$ with $n$ observations. By \eqref{eq:variance}, the posterior standard deviation is positive on $\X$, and we define the \emph{standardized posterior error}
\[
  Z_H(x)=\frac{f(x)-\mu_H(x)}{\sigma_H(x)},\qquad x\in\X .
\]
Conditionally on $H$, the process $Z_H$ is a centered GP with unit variance at every point. A coefficient $b\ge0$ satisfies $f(x)\le\mu_H(x)+b\,\sigma_H(x)$ for all $x\in\X$ if and only if $b\ge\sup_{x\in\X}Z_H(x)$. The smallest such coefficient is therefore the positive part of this supremum, and its conditional expectation can be compared across designs.

\begin{definition}[Posterior width]\label{def:width}
The \emph{posterior width} at a history $H$ and the \emph{worst-case posterior width} for $n$ observations are
\begin{equation}\label{eq:wdef}
 W_H=\Bigl(\sup_{x\in\X}Z_H(x)\Bigr)_+,\qquad
 w_k(n)=\sup_{x_{1:n}\in\X^n}\E[W_H\mid H].
\end{equation}
\end{definition}

The conditional law of $Z_H$ given $H$ depends on the history only through its design. For a fixed design, the conditional expectation in \eqref{eq:wdef} thus does not depend on the observed values, and for a history collected adaptively by an acquisition function it coincides with the conditional expectation for the fixed design with the same points (Appendix~\ref{aw:section}). The supremum in \eqref{eq:wdef} ranges over all designs with $n$ points, including designs with repeated points. The name of $W_H$ reflects that $\E[W_H\mid H]$ is the Gaussian width of the set of unit vectors that index $Z_H$ in a feature space of the kernel, together with the origin (Appendix~\ref{aw:cov}). We write $w_{\se}(n)$ for the SE kernel and $w_{\mat,\nu}(n)$ for the \Matern{} kernel with smoothness $\nu$.

\subsection{Worst-Case Order of the Posterior Width}\label{sec:wmain}
The following theorem is the main result of this section.

\begin{theorem}[Worst-case posterior width]\label{thm:width}
Let Assumption~\ref{ass:model} hold. As $n\to\infty$,
\[
 w_{\se}(n)\asymp\sqrt{\log\log n}\qquad\text{and}\qquad
 w_{\mat,\nu}(n)\asymp\sqrt{\log n}\quad\text{for every }\nu>0 .
\]
Moreover, for every history $H$ with $n$ observations and every $u\ge0$,
\begin{equation}\label{eq:wtail}
 \Prob\bigl(W_H>w_k(n)+u\mid H\bigr)\le e^{-u^2/2},
\end{equation}
and the worst-case conditional second moment satisfies $\sup_{x_{1:n}\in\X^n}\E[W_H^2\mid H]\asymp w_k(n)^2$.
\end{theorem}

\begin{proofsketch}
The proof is given in Appendix~\ref{aw:section}. In a feature space of the kernel, $Z_H$ is an isonormal Gaussian process indexed by unit vectors, and the three parts of the proof bound the size of this index set.

\emph{Upper bound for the SE kernel.} The SE kernel has an explicit feature expansion whose features up to total degree $p$ are polynomials multiplied by a common positive factor. After conditioning and standardization, the corresponding directions lie on a normalized polynomial image of the $d$ input variables. The covering entropy of such an image at scale $\epsilon$ is $O(d\log(p/\epsilon))$, uniformly over the linear transformation that the posterior covariance induces, so that its Gaussian width is $O(\sqrt{d\log p})$. The factorial decay of the remaining features allows a degree $p$ of order $\log n/\log\log n$, even after division by the smallest possible posterior standard deviation $s_n$. This gives the order $\sqrt{\log\log n}$.

\emph{Upper bound for \Matern{} kernels.} The canonical distance of $Z_H$ satisfies a H\"older bound whose constant is proportional to $1/s_n$. Dudley's entropy integral then gives the order $\sqrt{\log(1/s_n)}\asymp\sqrt{\log n}$.

\emph{Lower bounds.} Both lower bounds use the same witnessing design. We place the observations on a regular grid with $q$ sites per axis and replicate them evenly. The smallest eigenvalue of the prior Gram matrix of the grid is bounded below by $(2\pi q)^d\inf_{\omega\in[-\pi q,\pi q]^d}S(\omega)$, where $S$ is the spectral density of the kernel. If the number of replicates per site is large relative to the inverse of this eigenvalue, the standardized posterior errors at distinct sites are nearly uncorrelated, and their maximum is of order $\sqrt{\log(q^d)}$. The Gaussian spectral density of the SE kernel allows $q$ of order $\sqrt{\log n}$, whereas the polynomial spectral density of a \Matern{} kernel allows $q$ of order $n^{1/(2\nu+d)}/\log n$. The tail bound \eqref{eq:wtail} follows from Gaussian concentration.
\end{proofsketch}

Theorem~\ref{thm:width} separates the two kernel families. In the worst case, the posterior width for the SE kernel is of the order of the maximum of polylogarithmically many independent standard normal variables, whereas for a \Matern{} kernel it is of the order of the maximum of polynomially many, however large the smoothness $\nu$ is. A union bound over a discretization with polynomially many points, on which the existing coefficients are based, is thus sharp in order for \Matern{} kernels and loose for the SE kernel. In other words, a calibration of the coefficient by the posterior width can improve upon union bounds in order only for the SE kernel, on which the remainder of the paper focuses.

\subsection{Simultaneous Upper Posterior Band}\label{sec:band}
Theorem~\ref{thm:width} concerns the conditional expectation of the posterior width. Together with the tail bound \eqref{eq:wtail}, it also determines the smallest deterministic coefficient of an upper posterior band with a prescribed coverage, which is the type of coefficient that classical GP-UCB uses.

\begin{corollary}[Simultaneous upper posterior band]\label{cor:band}
Let Assumption~\ref{ass:model} hold. For $0<\eta<1$, let $c_k(n,\eta)$ be the smallest deterministic coefficient $c\ge0$ such that
\[
  \Prob\bigl(f(x)\le\mu_H(x)+c\,\sigma_H(x)\ \text{for all }x\in\X\bigm| H\bigr)\ge1-\eta
\]
for every history $H$ with $n$ observations. Uniformly over $0<\eta\le1/4$ and all sufficiently large $n$,
\[
      c_k(n,\eta)\asymp w_k(n)+\sqrt{\log(1/\eta)} .
\]
\end{corollary}

The proof is given in Appendix~\ref{aw:band}. Corollary~\ref{cor:band} determines how large a deterministic coefficient has to be when it must be valid for every design. At a fixed coverage, its square is of order $\log\log n$ for the SE kernel. For \Matern{} kernels, in contrast, it is of order $\log n$, so that the logarithmic growth is intrinsic to such a coefficient and not an artifact of union bounds. The coverage in Corollary~\ref{cor:band} is simultaneous over the domain at a fixed number of observations. To extend it to all rounds by a union bound, as in the high-probability analysis of GP-UCB \citep{srinivas2010gaussian}, one allocates failure probabilities $\eta_t$ proportional to $t^{-2}$. The term $\sqrt{\log(1/\eta_t)}$ is then of order $\sqrt{\log t}$ and dominates $w_{\se}(t-1)$ for large $t$. The analysis of the BCR in Section~\ref{sec:regret} does not need this allocation, because it controls the exploration bonus through conditional expectations rather than through a coverage that is simultaneous over the rounds.

\subsection{Designs Concentrated in a Ball}\label{sec:ball}
The witnessing designs of Theorem~\ref{thm:width} spread their observations over a grid that covers the domain. An acquisition function with small regret, in contrast, places most of its queries near the maximizers of the objective. The following proposition shows that the posterior width, which is still a supremum over the whole domain, can be of much smaller order for designs of this kind. We write $B(z,r)$ for the Euclidean ball with center $z$ and radius $r$.

\begin{proposition}[Designs concentrated in a ball]\label{prop:ball-width}
Let Assumption~\ref{ass:model} hold with the SE kernel. Uniformly over $n\ge1$, $z\in\X$, and $0<r\le1$, the designs whose $n$ queries all lie in $B(z,r)\cap\X$ satisfy
\[
 \sup_{x_{1:n}\in(B(z,r)\cap\X)^n}\E[W_H\mid H]
 \asymp \sqrt{\log\Bigl(2+\frac{\log(e+n)}{\log(e/r)}\Bigr)}.
\]
In particular, for every fixed $a>0$, every design with $n$ queries in a ball of radius $r\le n^{-a}$ satisfies $\E[W_H\mid H]\asymp1$.
\end{proposition}

The proof is given in Appendix~\ref{aw:ball}. The bound interpolates between the order $\sqrt{\log\log n}$ of Theorem~\ref{thm:width} at $r=1$ and a constant order for radii that decrease polynomially in $n$. An example of such a radius is $n^{-1/4}$, the distance from a nondegenerate maximizer at which the gap of a query is of order $n^{-1/2}$. The upper bound rests on an expansion of the posterior error around $z$, whose remainder is bounded by a multiple of the posterior standard deviation at every point of the domain, including the points far from the ball.

Proposition~\ref{prop:ball-width} shows that the worst-case order of Theorem~\ref{thm:width} is not attained by every design, and that the posterior width at the history that an acquisition function actually reaches can be smaller than $w_k(n)$. The coefficient that a UCB needs thus depends on the history. A coefficient that is calibrated for the worst case is larger than necessary, whereas a draw from the conditional law of the posterior width at the current history adapts to the design. Section~\ref{sec:coef} builds on this observation.

\section{Posterior-Width UCB}\label{sec:coef}

Section~\ref{sec:width} shows that the coefficient that a UCB needs depends on the history. This section calibrates the coefficient at the current history instead of for the worst case. Section~\ref{sec:pw} states \PW{}, which uses a draw of the posterior width at the current history as its exploration coefficient. Section~\ref{sec:optimism} shows that \PW{} satisfies expected optimism, and Section~\ref{sec:size} compares the size of its coefficient with the schedules of Section~\ref{sec:ucb}.

Throughout this section, we fix a round $t$ and abbreviate $\mu=\mu_{t-1}$ and $\sigma=\sigma_{t-1}$. Given $H_{t-1}$, let $G_t\sim\mathrm{GP}(0,k_{t-1})$ be a fresh sample path of the posterior error, drawn independently of $f$, and define
\begin{equation}\label{eq:wt}
  W_t=\Bigl(\max_{x\in\X}\frac{G_t(x)}{\sigma(x)}\Bigr)_+ .
\end{equation}
Conditionally on $H_{t-1}$, the process $G_t$ has the law of $f-\mu$. Hence $W_t$ has the conditional law of the posterior width $W_{H_{t-1}}$ in \eqref{eq:wdef}, while it is conditionally independent of $f$.

\subsection{Algorithm}\label{sec:pw}
\PW{} is the UCB-type acquisition function with the exploration coefficient $Q_t=W_t$. Algorithm~\ref{alg:pw} states it. Through the standardization in \eqref{eq:wt}, a large fluctuation of $G_t$ at a point with a small posterior standard deviation can raise the coefficient, whereas the query is still selected on the original scale of the objective through $\mu+W_t\sigma$. For a finite set of candidate points, one draw of a Gaussian vector and two scans of the candidate points implement Algorithm~\ref{alg:pw} exactly, given a factor of the posterior covariance matrix. On a continuous domain, the version that we analyze uses exact maximizers of the standardized sample path and of the UCB, which amounts to one more global maximization per round than GP-UCB.

\begin{algorithm}[H]
\caption{Posterior-width UCB (\PW)}\label{alg:pw}
\textbf{Inputs.} Domain $\X$, kernel $k$, noise variance $\lambda$.\\
For each round $t=1,2,\ldots$, given the history $H_{t-1}$:
\begin{enumerate}
\setlength{\itemsep}{1pt}\setlength{\parskip}{0pt}
\item Compute the posterior mean $\mu_{t-1}$, covariance $k_{t-1}$, and standard deviation $\sigma_{t-1}$ from \eqref{eq:posterior}.
\item Draw $G_t\sim\mathrm{GP}(0,k_{t-1})$ and set $W_t=\bigl(\max_{x\in\X}G_t(x)/\sigma_{t-1}(x)\bigr)_+$.
\item Select $X_t\in\argmax_{x\in\X}\{\mu_{t-1}(x)+W_t\,\sigma_{t-1}(x)\}$ and observe $Y_t=f(X_t)+\varepsilon_t$.
\end{enumerate}
\end{algorithm}

\subsection{Expected Optimism}\label{sec:optimism}
Recall from Section~\ref{sec:ucb} that $U_H(b)$ denotes the maximum of the UCB with the coefficient $b$ at the history $H$. The following lemma shows that \PW{} satisfies expected optimism by construction.

\begin{lemma}[Expected optimism of \PW]\label{lem:optimism}
For every history $H_{t-1}$ and every realization of $G_t$,
\begin{equation}\label{eq:pathwise}
  \max_{x\in\X}\{\mu(x)+G_t(x)\}\le U_{H_{t-1}}(W_t).
\end{equation}
Consequently, $\E[f^\star\mid H_{t-1}]\le\E[U_{H_{t-1}}(W_t)\mid H_{t-1}]$.
\end{lemma}
\begin{proof}
For every $x\in\X$, $G_t(x)=\sigma(x)\,G_t(x)/\sigma(x)\le W_t\,\sigma(x)$, which gives \eqref{eq:pathwise}. Conditionally on $H_{t-1}$, the process $\mu+G_t$ has the law of $f$, so the left side of \eqref{eq:pathwise} has the conditional law of $f^\star$. Taking conditional expectations in \eqref{eq:pathwise} proves the second claim.
\end{proof}

In IRGP-UCB, expected optimism is obtained from a union bound over a finite domain or over a discretization, which determines the shift of the distribution of the coefficient. For \PW{}, it follows from the comparison \eqref{eq:pathwise}, which holds for every draw and at every history, and there is no tuning parameter.

\subsection{Size of the Coefficient}\label{sec:size}
Since $W_t$ has the conditional law of $W_{H_{t-1}}$ given $H_{t-1}$, Theorem~\ref{thm:width} describes the size of the coefficient of \PW{} at every history. For the SE kernel, its conditional expectation is at most $w_{\se}(t-1)$, which is of order $\sqrt{\log\log t}$, and by \eqref{eq:wtail} it exceeds $w_{\se}(t-1)+u$ with a conditional probability of at most $e^{-u^2/2}$ for every $u\ge0$. In comparison, the coefficients of the two schedules in Section~\ref{sec:ucb} are of order $\sqrt{\log t}$. Lemma~\ref{lem:moments} in Section~\ref{sec:conditions} states this comparison in terms of the moments that the regret analysis requires. The following two remarks relate \PW{} to IRGP-UCB on finite domains and describe an analytic alternative to the draw of a sample path.

\begin{remark}[Relation to IRGP-UCB on finite domains]\label{rem:irgp}
Suppose that the domain is a finite set $\X$ with $|\X|\ge2$. IRGP-UCB then uses the coefficient $B_t=\sqrt{2\log(|\X|/2)+2E_t}$ with a unit exponential random variable $E_t$ \citep{takeno2023randomized}. A union bound over the $|\X|$ standard normal variables $G_t(x)/\sigma(x)$ gives, for $u\ge0$,
\begin{equation}\label{eq:dominance}
 \Prob(W_t>u\mid H_{t-1})\le\min\{1,|\X|(1-\Phi(u))\}
 \le\min\{1,(|\X|/2)e^{-u^2/2}\}=\Prob(B_t>u).
\end{equation}
Hence the coefficient of \PW{} is stochastically dominated by that of IRGP-UCB at every history. In particular, $\E[W_t^2\mid H_{t-1}]\le\E B_t^2=2+2\log(|\X|/2)$, and the argument of Section~\ref{sec:global} recovers the BCR bound $\sqrt{C_\lambda(2+2\log(|\X|/2))\,T\gamma_T}$ of IRGP-UCB for \PW{}. The domination holds at any common history, whereas two acquisition functions that start from the same history subsequently query different points.
\end{remark}

\begin{remark}[Analytic calibration]\label{rem:analytic}
If a draw of a sample path is to be avoided, the coefficient can be drawn as $B_t=b_{t-1}+\sqrt{2E_t}$. Here $E_t$ is a unit exponential random variable that is drawn afresh in every round, independently of the history, the objective, and the posterior draw, and $b_n$ is a deterministic upper bound on $w_k(n)$ of the order in Theorem~\ref{thm:width}, such as \eqref{aw:calibration} for the SE kernel. By \eqref{eq:wtail}, this coefficient stochastically dominates $W_t$ given $H_{t-1}$, and $U_H$ is nondecreasing, so that expected optimism continues to hold. If a shifted exponential distribution of $B_t^2$ is preferred, as in IRGP-UCB, the choice $B_t=\sqrt{2b_{t-1}^2+4E_t}$ dominates the previous one and has the second moment $2b_{t-1}^2+4$. The BCR bounds that we prove for \PW{} in Section~\ref{sec:regret} also hold for these two analytic calibrations (Appendix~\ref{ac:conditions}). However, the available bound $b_n$ for the SE kernel involves a large explicit constant, whereas Algorithm~\ref{alg:pw} draws the actual posterior width and has no constant to set.
\end{remark}

A small coefficient yields a small regret only together with control of the posterior standard deviations at the queries, which Section~\ref{sec:regret} provides.

\section{Bayesian Cumulative Regret through Localization}\label{sec:regret}

Section~\ref{sec:coef} provides a small exploration coefficient. This section controls the posterior standard deviations at the queries and thereby turns a small coefficient into a small BCR. Section~\ref{sec:conditions} reduces the BCR of a UCB-type acquisition function to the moments of its coefficients, under two conditions that \PW{}, classical GP-UCB, and IRGP-UCB satisfy. Section~\ref{sec:global} derives a first bound from the maximum information gain $\gamma_T$ of the whole domain. The next three subsections replace $\gamma_T$ by local quantities. Section~\ref{sec:occupancy} bounds the expected number of grid cells that the near-optimal set of the objective occupies. Section~\ref{sec:local} combines this bound with a local information gain bound, which replaces $\gamma_T$ by a factor of order $\log T$. Section~\ref{sec:smooth} refines the analysis of the queries within a cell and reduces this factor to the order $\log\log T$, which gives the main regret bound of this paper. Section~\ref{sec:lower} gives a lower bound with the same power of $T$. The moment bounds in Section~\ref{sec:conditions} and the results in Sections~\ref{sec:occupancy}--\ref{sec:lower} concern the SE kernel, and Section~\ref{sec:matern} discusses \Matern{} kernels.

\subsection{Reduction to the Moments of the Coefficients}\label{sec:conditions}
Throughout this subsection, we abbreviate $\mu=\mu_{t-1}$ and $\sigma=\sigma_{t-1}$ at a fixed round $t$, and we recall that $v_t=\sigma_{t-1}(X_t)$ is the posterior standard deviation at the query of round $t$. Consider a UCB-type acquisition function with the exploration coefficients $Q_t$, as defined in Section~\ref{sec:ucb}. For \PW{}, $Q_t=W_t$. We call the product $Q_tv_t$ the \emph{exploration bonus} of round $t$. The following lemma shows that, under expected optimism, the expected regret of a round is at most its expected exploration bonus.

\begin{lemma}[Bonus inequality]\label{lem:bonus}
Suppose that, given $H_{t-1}$, the coefficient $Q_t$ is independent of $f$, and that $X_t$ maximizes $\mu+Q_t\sigma$ under a fixed measurable tie rule. If $\E[f^\star\mid H_{t-1}]\le\E[U_{H_{t-1}}(Q_t)\mid H_{t-1}]$, then
\[
  \E\bigl[f^\star-f(X_t)\mid H_{t-1}\bigr]\le\E\bigl[Q_t v_t\mid H_{t-1}\bigr].
\]
In particular, \PW{} satisfies
\begin{equation}\label{eq:bonus}
       \BR_T\le\E\sum_{t=1}^T W_t v_t .
\end{equation}
\end{lemma}
\begin{proof}
Conditionally on $H_{t-1}$ and $Q_t$, the query $X_t$ is fixed, and the conditional mean of $f(X_t)$ is $\mu(X_t)$. Since $U_{H_{t-1}}(Q_t)=\mu(X_t)+Q_t v_t$, subtracting $\E[f(X_t)\mid H_{t-1}]=\E[\mu(X_t)\mid H_{t-1}]$ from both sides of the assumed inequality proves the first claim. For \PW{}, the assumption holds by Lemma~\ref{lem:optimism}, and summing over the rounds gives \eqref{eq:bonus}.
\end{proof}

Lemma~\ref{lem:bonus} requires expected optimism at every history. On a continuous domain, the schedules of classical GP-UCB and IRGP-UCB in Section~\ref{sec:ucb} guarantee it only on a grid that is refined over the rounds, which leaves a discretization error that is summable over the rounds. The following conditions allow for such an error. They also bound the tails of the coefficients, which the localization in Sections~\ref{sec:local} and~\ref{sec:smooth} uses to truncate them.

\begin{definition}[Coefficient conditions]\label{def:conditions}
An acquisition function satisfies the \emph{coefficient conditions} if there exist nonnegative random variables $(Q_t)_{t\ge1}$ and constants $C_0,C_1\ge0$ and $A>0$ such that, for every horizon $T\ge1$,
\begin{align}
 \BR_T &\le C_0+\E\sum_{t=1}^T Q_t v_t , \label{eq:cond-bonus}\\
 \sum_{t=1}^T \E\bigl(Q_t-A\sqrt{\log(e+T)}\bigr)_+ &\le C_1 . \label{eq:capmain}
\end{align}
We write
\[
  M_T=\E\sum_{t=1}^TQ_t^2\qquad\text{and}\qquad S_T=\Bigl(\frac1T\sum_{t=1}^T\E Q_t^4\Bigr)^{1/4}
\]
for the cumulative second moment and the normalized fourth moment of the coefficients.
\end{definition}

The bonus condition \eqref{eq:cond-bonus} generalizes \eqref{eq:bonus} by an additive constant, and the tail condition \eqref{eq:capmain} states that the coefficients rarely exceed the order $\sqrt{\log T}$. The two moments measure the size of the coefficients, and $M_T\le TS_T^2$ by Jensen's inequality. The bounds in Sections~\ref{sec:global} and~\ref{sec:local} depend on the acquisition function only through $M_T$, and the main bound in Section~\ref{sec:smooth} depends on it only through $S_T$. The following lemma verifies the coefficient conditions for \PW{} and for the two schedules of Section~\ref{sec:ucb}, and it bounds the moments of their coefficients.

\begin{lemma}[Moments and tails of the coefficients]\label{lem:moments}
Let Assumption~\ref{ass:model} hold with the SE kernel.
\begin{enumerate}
\renewcommand{\labelenumi}{(\roman{enumi})}
\item \PW{} satisfies the coefficient conditions with $Q_t=W_t$ and $C_0=0$, and its coefficients satisfy $M_T=O(T\log\log T)$ and $S_T=O(\sqrt{\log\log T})$.
\item Classical GP-UCB with the schedule \eqref{eq:ucb-schedule} and IRGP-UCB with the schedule \eqref{eq:irgp-schedule} satisfy the coefficient conditions with $Q_t$ equal to their exploration coefficients, and $M_T=O(T\log T)$ and $S_T=O(\sqrt{\log T})$.
\end{enumerate}
\end{lemma}

The proof is given in Appendix~\ref{ac:moments}. For \PW{}, the moments follow from Theorem~\ref{thm:width}, and the bounds on $S_T^2$ and on $M_T/T$ are of the order of $w_{\se}(T)^2$. Lemma~\ref{lem:moments} thus reduces the comparison of the three acquisition functions to the size of their coefficients: the squared coefficient of \PW{} is of order $\log\log T$, whereas those of the two other acquisition functions are of order $\log T$.

\subsection{A First Regret Bound from the Maximum Information Gain}\label{sec:global}
Combining the bonus condition with the bound on the posterior variances in \eqref{eq:variance} gives a first BCR bound.

\begin{theorem}[BCR bound from the maximum information gain]\label{thm:global}
Let Assumption~\ref{ass:model} hold. Every acquisition function that satisfies \eqref{eq:cond-bonus} has
\[
  \BR_T\le C_0+\sqrt{C_\lambda\,\gamma_T\,M_T}.
\]
In particular, for \PW{} under the SE kernel,
\[
  \BR_T = O\bigl(\sqrt{T\gamma_T\log\log T}\bigr)=O\bigl(\sqrt{T\log^{d+1}T\,\log\log T}\bigr).
\]
\end{theorem}
\begin{proof}
By the Cauchy--Schwarz inequality and \eqref{eq:variance},
\[
 \E\sum_{t=1}^TQ_tv_t\le\Bigl(\E\sum_{t=1}^TQ_t^2\Bigr)^{1/2}\Bigl(\E\sum_{t=1}^Tv_t^2\Bigr)^{1/2}\le\sqrt{M_T\,C_\lambda\gamma_T},
\]
and \eqref{eq:cond-bonus} gives the first claim. The second claim follows from Lemma~\ref{lem:moments} and $\gamma_T=O(\log^{d+1}T)$.
\end{proof}

Theorem~\ref{thm:global} improves upon the BCR bounds of $O(\sqrt{T\gamma_T\log T})$ that are available for classical GP-UCB and IRGP-UCB on continuous domains by a factor of order $\sqrt{\log T/\log\log T}$, which reflects the smaller order of the posterior width. However, the bound still contains the maximum information gain $\gamma_T$ of the whole domain. It enters through the second property in \eqref{eq:variance}, which charges every query to the information that can be gathered anywhere in the domain. The remainder of this section replaces it by a local quantity.

\subsection{Expected Occupancy of the Near-Optimal Set}\label{sec:occupancy}
Queries with small regret lie in a small random set around the maximizers of the objective, and the posterior variances at these queries are controlled by the information that can be gathered in this set alone. To make this observation precise, define, for $u>0$, the \emph{near-optimal set}
\[
  \Nopt_u=\{x\in\X:\ f^\star-f(x)\le u\}.
\]
For a gap scale $0<\delta\le1$, partition $\X$ into regular cells of side $h=1/\lceil\delta^{-1/2}\rceil$, and let $J_\delta(h)$ denote the number of cells whose closures intersect $\Nopt_{2\delta}$. We say that these cells are \emph{occupied}, and we call $J_\delta(h)$ the \emph{occupancy} of the near-optimal set at the gap scale $\delta$. For an objective with a single nondegenerate maximizer in the interior of the domain, the set $\Nopt_{2\delta}$ is contained in a ball whose radius is of order $\sqrt\delta$ for small $\delta$, and the occupancy is bounded. The following proposition shows that the occupancy remains bounded in expectation over the prior, although a sample path can have several separated near-optimal regions or a maximizer on the boundary.

\begin{proposition}[Expected occupancy]\label{prop:occupancy}
Let Assumption~\ref{ass:model} hold with the SE kernel. Then
\[
  \sup_{0<\delta\le1}\E J_\delta(h)<\infty .
\]
\end{proposition}

\begin{proofsketch}
The proof is given in Appendix~\ref{al:occupancy}. Consider a cell with $j$ coordinates along which a step of length $h$ in both directions stays inside the domain. If the cell contains a point of $\Nopt_{2\delta}$, a Taylor expansion along each of these coordinates forces the corresponding partial derivatives at the center of the cell to be of size $O(h(1+\Gamma))$, where $\Gamma$ is the supremum of the norm of the Hessian of $f$ over the domain. We regress the Hessian field on this $j$-dimensional Gaussian vector of partial derivatives, so that the residual field is independent of the vector. Conditionally on the residual field, the bounded density of the vector shows that the cell intersects $\Nopt_{2\delta}$ with probability $O(h^j)$. Since there are $O(h^{-j})$ cells of this type, the expected number of occupied cells of each type is bounded. The argument covers maximizers on the boundary and several separated near-optimal regions, and the dimension enters only through the constants.
\end{proofsketch}

In dimensions $d\le2$, Proposition~\ref{prop:occupancy} also follows from \citet[Theorem~1.1]{ota2026}.

\subsection{A First Localized Bound}\label{sec:local}
We first localize the bound of Theorem~\ref{thm:global}. The following theorem applies to every acquisition function that satisfies the coefficient conditions of Definition~\ref{def:conditions}, and its leading term depends on the acquisition function only through the cumulative second moment $M_T$ of the coefficients.

\begin{theorem}[Localization with the local information gain]\label{thm:local}
Let Assumption~\ref{ass:model} hold with the SE kernel. Fix a noninteger $\beta>2$ and $\rho\in(1/\beta,1/2)$. For every acquisition function that satisfies the coefficient conditions, there exists a constant $C$ that depends only on $d$, the kernel parameters, $\lambda$, $\beta$, $\rho$, and the constants of Definition~\ref{def:conditions} such that, for all $T\ge1$,
\begin{equation}\label{eq:localbound}
 \BR_T\le C\Bigl[\sqrt{M_T\log(e+T)}+T^{\rho}\bigl(\log(e+T)\bigr)^{2+d/(2\beta)}\Bigr],
\end{equation}
where the second term is $o(\sqrt T)$.
\end{theorem}

\begin{proofsketch}
The proof is given in Appendix~\ref{al:summation}. It has three components.

\emph{Local information gain.} Inside a cell of side $r$, projecting the spectral features of the kernel onto their Taylor expansion of order $\lfloor\beta\rfloor$ at the center of the cell gives a covariance of fixed rank and a residual whose trace is $O(Nr^{2\beta})$ for $N$ queries. Consequently, the sum of the posterior variances at $N$ queries in the cell is $O(\log T+Nr^{2\beta})$ (Lemma~\ref{al:projection}). This is a deterministic statement about an arbitrary subsequence of the realized queries, because discarding the remaining observations only increases the posterior variances. In particular, the subsequence may be selected with knowledge of the whole sample path.

\emph{Queries with small gaps.} Let $\delta_*=T^{-\rho}$. The queries whose gap is below $\delta_*$ lie in $\Nopt_{2\delta_*}$. By Proposition~\ref{prop:occupancy} and the local information gain bound with $r$ of order $\sqrt{\delta_*}$, the expected sum of their posterior variances is $O(\log T+T\delta_*^{\beta})=O(\log T)$. By the Cauchy--Schwarz inequality, their expected exploration bonus is $O(\sqrt{M_T\log T})$, which is the leading term of \eqref{eq:localbound}.

\emph{Queries with large gaps.} We group the remaining queries by dyadic gap scales $\delta\ge\delta_*$. By the tail condition \eqref{eq:capmain}, the coefficients can be truncated at $A\sqrt{\log(e+T)}$ at a bounded cost. Young's inequality then bounds each truncated exploration bonus by a small multiple of $\delta$, which is at most a small multiple of the gap of the query, plus a multiple of $(\log T)\,v_t^2/\delta$. After a polylogarithmic subdivision of the occupied cells, the residual part of the local information gain bound is absorbed into the gaps as well, and the fixed-rank parts sum to the second term of \eqref{eq:localbound}.

The bonus condition \eqref{eq:cond-bonus} is an unconditional inequality, and the proof partitions its right side according to the gaps of the queries. This order of the argument allows the gap groups to depend on the whole sample path.
\end{proofsketch}

Compared with Theorem~\ref{thm:global}, the maximum information gain $\gamma_T$ has been replaced by a factor of order $\log T$. By Lemma~\ref{lem:moments}, the bound \eqref{eq:localbound} is $O(\sqrt{T\log T\log\log T})$ for \PW{} and $O(\sqrt T\log T)$ for classical GP-UCB and IRGP-UCB, which removes the factor $\log^{(d+1)/2}T$ from the bounds of Section~\ref{sec:global}.

\subsection{The Main Regret Bound}\label{sec:smooth}
The factor $\log T$ in \eqref{eq:localbound} bounds the sum of the posterior variances at the queries in a single occupied cell. As a bound on this sum, it cannot be improved, because it is already attained by $N$ evaluations of a single point, for which the posterior variance before the $j$th evaluation is of order $1/j$. The regret, however, depends on the posterior standard deviations through the exploration bonuses $Q_tv_t$. For repeated evaluations of a single point, the sum of the standard deviations is of order $\sum_{j\le N}j^{-1/2}\asymp\sqrt N$, whereas the Cauchy--Schwarz inequality behind \eqref{eq:localbound} bounds it by $(N\sum_{j\le N}j^{-1})^{1/2}\asymp\sqrt{N\log N}$. The following theorem, which is our main regret bound, removes this loss. In exchange, it depends on the coefficients through their normalized fourth moment $S_T$ instead of $M_T$.

\begin{theorem}[BCR bounds for smooth kernels]\label{thm:gradient-local}
Let Assumption~\ref{ass:model} hold with the SE kernel. For every acquisition function that satisfies the coefficient conditions with $S_T<\infty$, there exists a constant $C$ that depends only on $d$, the kernel parameters, $\lambda$, and the constants of Definition~\ref{def:conditions} such that, for all $T\ge1$,
\begin{equation}\label{eq:gradient-local}
 \BR_T\le C\sqrt T\Bigl(1+S_T\sqrt{\log\log(e^e+T)}\Bigr).
\end{equation}
In particular, the following bounds hold.
\begin{enumerate}
\renewcommand{\labelenumi}{(\roman{enumi})}
\item For \PW{}, $\BR_T=O(\sqrt T\log\log T)$.
\item For classical GP-UCB with the schedule \eqref{eq:ucb-schedule} and for IRGP-UCB with the schedule \eqref{eq:irgp-schedule}, $\BR_T=O(\sqrt{T\log T\log\log T})$.
\end{enumerate}
\end{theorem}

\begin{proofsketch}
The proof is given in Appendix~\ref{al:gradient-local}. The queries with large gaps are treated as in Theorem~\ref{thm:local} and contribute $O(\sqrt T)$. We describe the treatment of the queries whose gap is below a gap scale $\delta$ of order $T^{-1/2}$ up to a logarithmic factor. These queries lie in the occupied cells at the gap scale $\delta$, whose side $h$ is of order $\sqrt\delta$.

\emph{Common level and spatial variation.} Consider one of these cells, and represent the posterior covariance by feature vectors, so that the posterior variance at a point is the squared norm of its feature vector. Suppose that the feature vectors of the queries in the cell lie within a distance $\varsigma$ of the feature vector of a fixed point of the cell, where $\varsigma$ is of order $\delta$ up to a logarithmic factor. Each of these feature vectors then splits into its component along the feature vector of this point and a remainder of norm at most $\varsigma$. The first component carries the uncertainty about the level of the objective on the cell, which all queries in the cell share, and its contribution to the posterior variance at the $j$th query in the cell is $O(1/j)$. The remainder carries the uncertainty about the spatial variation of the objective within the cell. Since the remainders are small and, up to a negligible error, confined to a subspace of fixed dimension, their information gain is $O(\log(1+T\varsigma^2))=O(\log\log T)$, and so is the sum of their contributions to the posterior variances.

\emph{Posterior uncertainty about the gradient.} The feature vectors of two points of a cell are close if the posterior uncertainty about the difference of the objective between these points is small, and to first order this difference is determined by the gradient of the objective on the cell. We distinguish two kinds of coordinates. Along an \emph{interior coordinate} of the cell, that is, a coordinate in which the cell is not adjacent to the boundary of the domain, the partial derivative must be of order $h$ up to a logarithmic factor for the cell to contain a point of $\Nopt_{2\delta}$, as in the proof of Proposition~\ref{prop:occupancy}. If the posterior standard deviation of this partial derivative exceeds a threshold of the same order with a larger logarithmic factor, this event has a small conditional probability given the history and the query, so that the rounds in which a query with a gap below $\delta$ falls into such a cell contribute a term of lower order. Once the posterior standard deviation is below the threshold, the first-order terms are small enough. Along a \emph{boundary coordinate} of the cell, the partial derivative need not be small, because a maximizer can lie on a face of the cube. However, unless this partial derivative is exceptionally close to zero, all points of the cell with a gap below $\delta$ lie within a distance of order $\delta$, up to a logarithmic factor, from the face, which again makes the first-order terms small.

\emph{Summation.} The expected number of the cells is bounded by Proposition~\ref{prop:occupancy}. For the common level, H\"older's inequality with the exponents $4$ and $4/3$ and the bound $\sum_{j\le N}j^{-2/3}=O(N^{1/3})$ in each cell give an expected exploration bonus of $O(T^{1/4}S_T\cdot T^{1/4})=O(\sqrt T\,S_T)$. For the spatial variation, the Cauchy--Schwarz inequality gives $O(\sqrt{M_T\log\log T})=O(\sqrt{T\log\log T}\,S_T)$. This proves \eqref{eq:gradient-local}, and the bounds for the three acquisition functions follow from the bounds on $S_T$ in Lemma~\ref{lem:moments}.
\end{proofsketch}

\begin{remark}[Sources of the improvement]\label{rem:sources}
Theorems~\ref{thm:global}, \ref{thm:local}, and~\ref{thm:gradient-local} separate three sources of improvement over the BCR bounds of $O(\sqrt{T\gamma_T\log T})$, which the first row of Table~\ref{tab:rates} states in explicit form. First, the localization replaces the maximum information gain $\gamma_T$ by a factor of order $\log T$. Second, the separation of the common level from the spatial variation reduces this factor to the order $\log\log T$. These two steps apply to every acquisition function that satisfies the coefficient conditions. In particular, they give $O(\sqrt{T\log T\log\log T})$ for classical GP-UCB and IRGP-UCB, where the factor $\log T$ is now the order of their squared coefficients, and they complement the high-probability bounds for GP-UCB in Table~\ref{tab:rates} by bounds on the BCR. Third, the posterior width reduces the squared coefficient from the order $\log T$ to the order $\log\log T$. This accounts for the difference between \PW{} and the two other acquisition functions in Table~\ref{tab:rates}, which is a factor of order $\sqrt{\log T/\log\log T}$.
\end{remark}

\subsection{Lower Bound}\label{sec:lower}
The next theorem shows that no acquisition function can improve the power of $T$ in Theorem~\ref{thm:gradient-local}. Lower bounds of this order are due to \citet{scarlett2018} in dimension one and to \citet{shekhar2021} in dimension $d$. We verify the bound under exactly the prior of Theorem~\ref{thm:gradient-local}.

\begin{theorem}[Lower bound]\label{thm:lower}
Let Assumption~\ref{ass:model} hold with the SE kernel. There exists a constant $c>0$ such that every acquisition function satisfies $\BR_T\ge c\sqrt T$ for all sufficiently large $T$.
\end{theorem}

\begin{proofsketch}
The proof in Appendix~\ref{ab:section} follows the binary testing argument of \citet{scarlett2018} and \citet[Proposition~1]{shekhar2021}. With positive prior probability, a sample path is close to a kernel section in the $C^2$ norm and therefore has a unique maximizer with uniform curvature and growth constants. We compare two translations of such a sample path by a distance of order $T^{-1/4}$ in opposite directions along one coordinate. The observations under the two translations cannot be distinguished reliably unless a regret of order $\sqrt T$ has been incurred, whereas a query on the wrong side of the midpoint between the two maximizers costs a regret of order $T^{-1/2}$ per round. By stationarity, both translated objectives have the prior of Assumption~\ref{ass:model} as their marginal law. The lower bound therefore holds for exactly the prior that is averaged in Theorem~\ref{thm:gradient-local}.
\end{proofsketch}

Theorems~\ref{thm:gradient-local} and~\ref{thm:lower} determine the optimal BCR for the SE kernel up to the factor $\log\log T$, where the upper bound is that of \PW{}. Whether this factor can be removed remains open.

\subsection{\texorpdfstring{\Matern{}}{Matern} Kernels}\label{sec:matern}
The results of this section use the SE kernel in two ways. The localization requires sample paths that are slightly more than twice differentiable, and the bound for \PW{} requires the order of the posterior width. The first requirement is also met by \Matern{} kernels with $\nu>2$, for which the localization applies without change. The second is not: by Theorem~\ref{thm:width}, the worst-case posterior width of a \Matern{} kernel is of order $\sqrt{\log n}$, as for the coefficients that are based on union bounds.

\begin{proposition}[\Matern{} kernels with $\nu>2$]\label{prop:matern}
Let Assumption~\ref{ass:model} hold with a \Matern{} kernel with $\nu>2$. Then Proposition~\ref{prop:occupancy}, Theorem~\ref{thm:local} for every noninteger $\beta\in(2,\nu)$, the bound \eqref{eq:gradient-local} of Theorem~\ref{thm:gradient-local}, and Theorem~\ref{thm:lower} remain valid. Moreover, \PW{}, classical GP-UCB with the schedule \eqref{eq:ucb-schedule}, and IRGP-UCB with the schedule \eqref{eq:irgp-schedule} satisfy the coefficient conditions with $S_T=O(\sqrt{\log T})$, so that each of the three acquisition functions has
\[
  \BR_T=O\bigl(\sqrt{T\log T\log\log T}\bigr).
\]
\end{proposition}

The proofs in Appendices~\ref{ac:section}--\ref{ab:section} are written for the SE kernel and for \Matern{} kernels with $\nu>2$ simultaneously, which proves Proposition~\ref{prop:matern}. For classical GP-UCB and IRGP-UCB, the proposition improves the available BCR bounds of $O(\sqrt{T\gamma_T\log T})$, in which $\gamma_T$ grows polynomially in $T$ for \Matern{} kernels, to the order $\sqrt T$ up to logarithmic factors. It thereby complements the high-probability bounds of this order by \citet{iwazaki2025} and \citet{takenoiwazaki2026}. In contrast to the SE kernel, however, the bound for \PW{} coincides with the bounds for the two other acquisition functions, because the posterior width enters through its worst-case order. Whether the posterior width along the histories that an acquisition function generates is of smaller order for \Matern{} kernels is open. For \Matern{} kernels with $\nu\le2$, whose sample paths are not twice differentiable, \PW{} satisfies the coefficient conditions with $M_T=O(T\log T)$ (Appendix~\ref{ac:moments}), and Theorem~\ref{thm:global} gives $\BR_T=O(\sqrt{T\gamma_T\log T})$. This bound has the order of the existing bounds for classical GP-UCB and IRGP-UCB, and it does not require differentiable sample paths.

\section{Numerical Experiments}\label{sec:exp}

This section evaluates \PW{} empirically. We first provide the main experimental setups, then give the main comments. 

\subsection{Setup}\label{sec:setup}
All experiments use finite domains, on which Algorithm~\ref{alg:pw} is implemented exactly and Remark~\ref{rem:irgp} applies. For $d\in\{4,6,8,10\}$, we restrict the SE prior with unit variance and length scale $0.2$ on $[0,1]^d$ to a finite set $\X_d$ of candidate points, with $|\X_d|=1{,}296$, $1{,}536$, $2{,}048$, and $4{,}096$, respectively. For each dimension, we draw $128$ independent objectives from the prior and keep all of them. The observation noise is Gaussian with standard deviation $0.1$, and every acquisition function uses the true kernel and noise variance. Within a draw, all acquisition functions share the same $2d$ initial queries and the same noise sequence. The horizons are $T=384$, $512$, $640$, and $768$ for $d=4$, $6$, $8$, and $10$, and they include the initial queries. We report the cumulative regret $\sum_{t=1}^T[\max_{x\in\X_d}f(x)-f(X_t)]$, whose average over the draws estimates the BCR in \eqref{eq:bcr} on $\X_d$. Appendix~\ref{app:exp} gives the details of the candidate sets, the initial queries, and the acquisition functions.

We compare nine acquisition functions. Two of them are UCB-type acquisition functions whose coefficients have a BCR guarantee on finite domains: classical GP-UCB with the coefficient of \citet{srinivas2010gaussian} at the failure probability $0.1$, which is labelled GP-UCB in the figures, and IRGP-UCB with the coefficient of Remark~\ref{rem:irgp}. Three are the practical variants of GP-UCB, IRGP-UCB, and the randomized GP-UCB (RGP-UCB) of \citet{berk2020randomised}, with the heuristic schedules of \citet[Section~5.2]{takeno2025regret}. The squared coefficients of GP-UCB-Practical and IRGP-UCB-Practical are $0.2\,d\log(2t)$ and $d/2+2E_t$ with a unit exponential random variable $E_t$, and RGP-UCB draws its squared coefficient from a gamma distribution with the mean $0.2\,d\log(2t)$. We further include the UCB-type acquisition function with the fixed coefficient $1$, and GP-EST \citep{wang2016est} and PIMS \citep{takeno2024pims}, which maximize the probability of exceeding an estimate and a posterior sample of the maximum of the objective, respectively. The ninth acquisition function is \PW{} with a multiplier. For $c\in(0,1]$, \PW{} with the multiplier $c$ uses the coefficient $cW_t$ in Algorithm~\ref{alg:pw}, so that $c=1$ is the acquisition function analyzed in Sections~\ref{sec:coef} and~\ref{sec:regret}. With $c=1$, \PW{} has the guarantees of Section~\ref{sec:regret}, but like the other coefficients with a guarantee, the full posterior width is conservative at the horizons of our experiments. Following the common practice of shrinking theoretically calibrated coefficients in experiments \citep{takeno2023randomized,takeno2025regret}, we therefore also consider multipliers $c<1$. In all tasks, the regret is smallest near $c=0.6$ (Section~\ref{sec:multiplier}), and we use this single value in the comparison.

\subsection{Comparison of the Acquisition Functions}\label{sec:comparison}

\begin{figure}[tb]
\centering
\includegraphics[width=\linewidth]{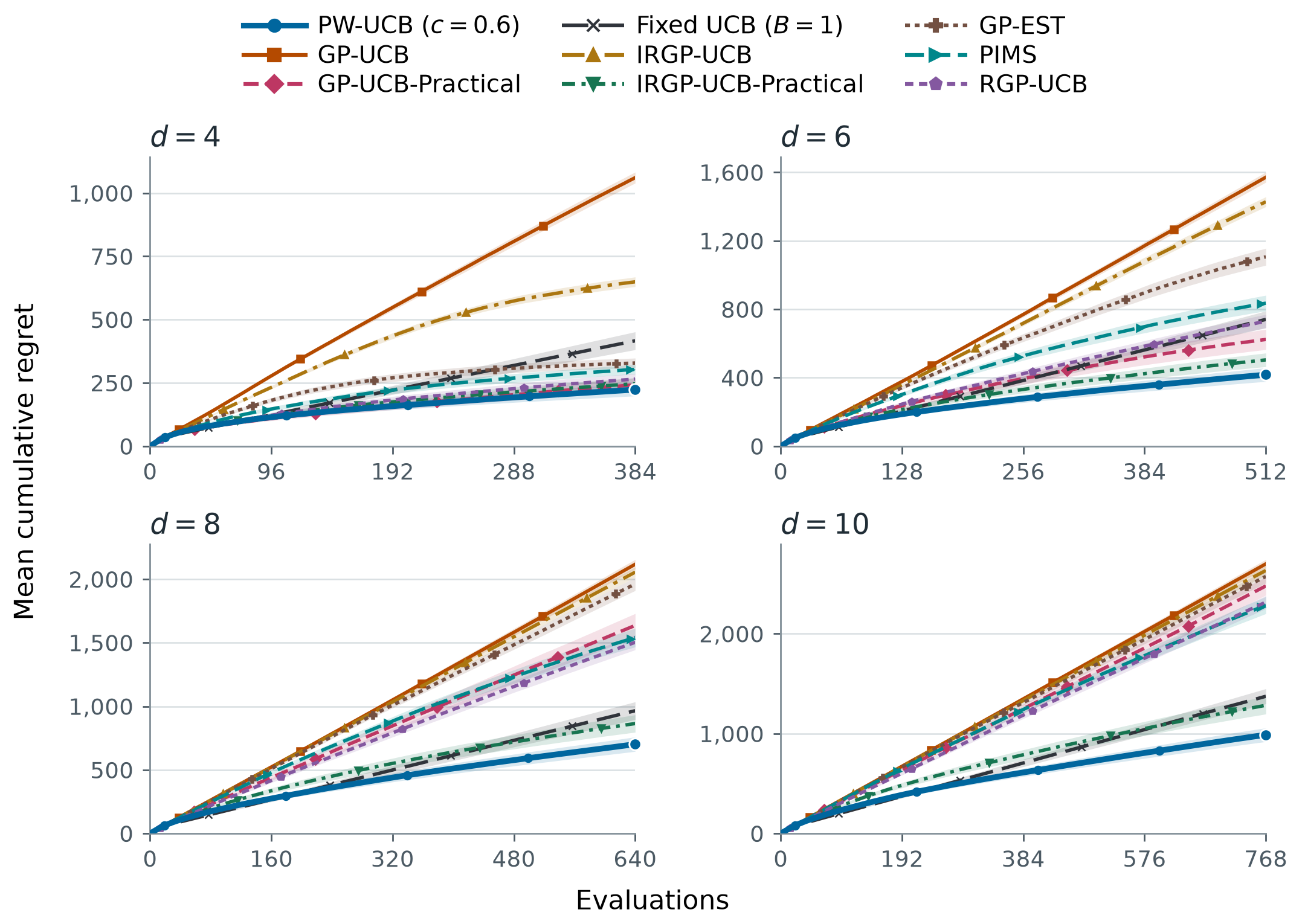}
\caption{Mean cumulative regret over $128$ objectives drawn from the SE prior in each dimension, as a function of the number of evaluations, which includes the $2d$ initial queries. Within each draw, the nine acquisition functions share the objective, the initial queries, and the observation noise. The bands are pointwise $95\%$ Student $t$ intervals for the means. In the legend, PW-UCB ($c=0.6$) uses the coefficient $0.6\,W_t$, GP-UCB is classical GP-UCB, and Fixed UCB ($B=1$) is the UCB-type acquisition function with the fixed coefficient $1$.}
\label{fig:se-prior}
\end{figure}

Figure~\ref{fig:se-prior} shows the mean cumulative regret of the nine acquisition functions. \PW{} with $c=0.6$ has the lowest mean regret at the horizon in all four dimensions, and its advantage grows with the dimension. In dimension four, the three best acquisition functions are close: the regret of \PW{} is $223$, compared with $242$ for GP-UCB-Practical and $246$ for IRGP-UCB-Practical, and the intervals overlap. In dimensions six, eight, and ten, the second-best acquisition function is IRGP-UCB-Practical, whose regret exceeds that of \PW{} by $21\%$, $23\%$, and $30\%$, and the intervals of the two acquisition functions at the horizon are disjoint. Table~\ref{tab:endpoints} in Appendix~\ref{app:exp} lists the means and standard errors at the horizon.

Classical GP-UCB and IRGP-UCB, the two acquisition functions in the figure whose coefficients have a BCR guarantee, lead to the highest regret in every dimension, and from dimension six on, their regret grows almost linearly over the whole horizon. This is the conservatism of the coefficients based on union bounds that motivates this paper. The full posterior width, $c=1$, has a guarantee as well, and it is the smallest of the three coefficients: it is stochastically dominated by the coefficient of IRGP-UCB at every history (Remark~\ref{rem:irgp}), and the coefficient of classical GP-UCB grows over the rounds in addition. The regret follows the same ordering. With $c=1$, the regret of \PW{} is lower than that of IRGP-UCB by $26\%$, $21\%$, $15\%$, and $10\%$ in dimensions four to ten, and lower than that of classical GP-UCB by $55\%$, $29\%$, $17\%$, and $12\%$ (Table~\ref{tab:endpoints}). The decrease of this gain with the dimension is consistent with the role of the correlations in Section~\ref{sec:width}. At a fixed length scale, the candidate points are less correlated in higher dimensions, and for weakly correlated standardized posterior errors a union bound is nearly tight.

The practical schedules behave differently across the dimensions. GP-UCB-Practical and RGP-UCB are competitive in dimension four, but their regret approaches that of the coefficients with a guarantee as the dimension increases, and in dimension ten it is within $6\%$ and $12\%$ of the regret of IRGP-UCB. Their squared coefficients are proportional to the dimension, and the coefficient of GP-UCB-Practical at the horizon increases from $2.3$ in dimension four to $3.8$ in dimension ten. The fixed coefficient $1$ shows the opposite pattern. Its regret is $86\%$ and $77\%$ above that of \PW{} in dimensions four and six, and $38\%$ and $39\%$ above it in dimensions eight and ten. The coefficient of \PW{} involves neither the dimension nor the round nor the number of candidate points. It is computed from the posterior at the current history, and the same multiplier performs well in all four dimensions.

\subsection{Additional Results: Role of the Multiplier}\label{sec:multiplier}
Figure~\ref{fig:pw-scaling} in Appendix~\ref{app:exp} shows the regret of \PW{} at the horizon for seven multipliers between $0.4$ and $1$. In every dimension, the regret first decreases and then increases in $c$, and $c=0.6$ has the lowest mean. Toward $c=1$, the regret increases quickly, and the full posterior width leads to between $2.1$ and $2.7$ times the regret of $c=0.6$. As for the other coefficients with a guarantee, expected optimism at every history is thus paid for at moderate horizons. The multiplier was selected on the objectives of Figure~\ref{fig:se-prior}, so that the figure is not an independent test of this choice, but the comparison is not sensitive to the exact value. In dimensions six, eight, and ten, the mean regret of \PW{} is below that of the eight other acquisition functions for every multiplier from $0.5$ to $1/\sqrt2$, and in dimension four this holds for $c=0.6$ and $c=1/\sqrt2$.

\section{Conclusions}\label{sec:conclusion}

We asked how large the exploration coefficient of GP-UCB has to be and what BCR GP-UCB attains with a coefficient of this size. The answer to the first part is the posterior width, the smallest nonnegative coefficient with which a UCB covers the objective over the whole domain. For the SE kernel, its worst-case order over all designs with $n$ noisy observations is $\sqrt{\log\log n}$, so that the logarithmic growth of the squared coefficient in existing analyses is an artifact of union bounds. \PW{} draws its coefficient from the conditional law of the posterior width at the current history. It satisfies expected optimism by construction and has no tuning parameter, and its coefficient is at most of order $\sqrt{\log\log t}$ at every history. For the second part, we reduced the BCR of a UCB-type acquisition function to the moments of its coefficients and developed a localization argument in expectation, which bounds the expected occupancy of the near-optimal set and separates the uncertainty about the common level of the objective on each occupied cell from the uncertainty about its spatial variation. For the SE kernel, this argument yields BCR bounds of $O(\sqrt T\log\log T)$ for \PW{}, which is optimal up to the factor $\log\log T$, and of $O(\sqrt{T\log T\log\log T})$ for classical GP-UCB and IRGP-UCB. In experiments with SE priors in dimensions four to ten, the posterior width leads to the lowest regret among the coefficients with a BCR guarantee, and \PW{} with its coefficient multiplied by $0.6$ attains the lowest mean regret among nine acquisition functions.

Several questions remain open. The factor $\log\log T$ between the upper bound for \PW{} and the lower bound has two sources, namely the worst-case order of the posterior width and the uncertainty about the spatial variation within an occupied cell. Proposition~\ref{prop:ball-width} shows that the posterior width is of constant order when the design concentrates around a point, which suggests that the first source can be removed by controlling the posterior width along the histories that the acquisition function generates rather than in the worst case. A control of this kind is also the only way in which the posterior width could yield a gain for \Matern{} kernels, for which its worst-case order is $\sqrt{\log n}$. On the practical side, the experiments show that the posterior width is conservative at moderate horizons and that a constant multiplier removes this conservatism at the price of the guarantee. An analysis of the scaled posterior width, or a smaller coefficient that retains a guarantee, would narrow this gap between theory and practice. Finally, it would be of interest to extend the analysis to unknown kernel parameters and to acquisition functions beyond the UCB.
\bibliographystyle{plainnat}
\bibliography{references}
\clearpage
\appendix
\section{Proofs for Section~\ref{sec:width}}
\label{aw:section}

This appendix proves Theorem~\ref{thm:width}, Corollary~\ref{cor:band}, and Proposition~\ref{prop:ball-width}. Appendix~\ref{aw:cov} represents the standardized posterior error in a feature space of the kernel. Appendices~\ref{aw:se} and~\ref{aw:matern} prove the upper bounds of Theorem~\ref{thm:width} for the SE and \Matern{} kernels, and Appendix~\ref{aw:lattice} proves the lower bounds and completes the proof of the theorem. Appendix~\ref{aw:band} proves Corollary~\ref{cor:band}, and Appendix~\ref{aw:ball} proves Proposition~\ref{prop:ball-width}.

Throughout the appendices, we write $\E_H$ and $\Prob_H$ for the conditional expectation and the conditional probability given a history $H$. For a fixed design, the same notation refers to the usual Gaussian posterior. The laws of the centered posterior and of the posterior width are determined by the design alone. The conditional laws given a history that an acquisition function has collected adaptively therefore satisfy the same bounds as for a fixed design, including designs with repeated points. To see this directly, condition in each round on the past and on the fresh internal randomness of the acquisition function. The query of the round is then fixed, and the new observation contributes exactly one Gaussian likelihood factor.

\subsection{Feature-Space Representation}
\label{aw:cov}

Choose a feature map $\psi$ into a Hilbert space such that $k(x,x')=\langle \psi(x),\psi(x')\rangle$ and $\|\psi(x)\|=1$. For $n$ observations at $x_1,\ldots,x_n$, let
\[
 \Sigma_H=\Bigl(I+\lambda^{-1}\sum_{i=1}^n
             \psi(x_i)\otimes\psi(x_i)\Bigr)^{-1},
 \qquad s_n=\Bigl(\frac{\lambda}{\lambda+n}\Bigr)^{1/2}.
\]
Gaussian conditioning gives the posterior covariance $k_H(x,x')=\langle\psi(x),\Sigma_H\psi(x')\rangle$. This identity follows from the conditioning formula \eqref{eq:posterior} and the inverse identity for finite-rank perturbations on the feature space. Since the positive operator $\sum_{i=1}^n\psi(x_i)\otimes\psi(x_i)$ has trace $n$,
\begin{equation}
 s_n^2 I\preceq \Sigma_H\preceq I,\qquad
 s_n\le\sigma_H(x)=\|\Sigma_H^{1/2}\psi(x)\|\le 1 .
 \label{aw:floor}
\end{equation}
This proves the first property in \eqref{eq:variance}. Moreover, the standardized posterior error $Z_H$ is the isonormal Gaussian process indexed by the unit vectors $\Sigma_H^{1/2}\psi(x)/\sigma_H(x)$, $x\in\X$. Adding the zero vector to this index set gives the posterior width $W_H$ as the supremum of the process, so that $\E_HW_H$ is the Gaussian width of the enlarged index set. Continuity and separability hold on the compact domain. The Gaussian concentration inequality for suprema \citep{adler2007} yields, whenever the expectation is finite,
\begin{equation}
 \max\bigl\{
  \Prob_H(W_H-\E_H W_H>u),\,
  \Prob_H(W_H-\E_H W_H<-u)
 \bigr\}\le e^{-u^2/2},\qquad u\ge 0 .
 \label{aw:borell}
\end{equation}

\subsection{Upper Bound for the SE Kernel}
\label{aw:se}

The geometric ingredient of the upper bound is an entropy bound for normalized polynomial images. General bounds for algebraic images are developed by \citet{zhang2025}. We give the following elementary version in order to make the dependence on the degree explicit.

\begin{lemma}[Normalized polynomial images]\label{aw:poly}
Let $F:\R^d\to\R^m$ have polynomial coordinates of total degree at most $p\ge1$, and let $U=\{F(x)/\|F(x)\|:x\in D,\ F(x)\ne0\}$ for a set $D\subset\R^d$. The Euclidean covering number $N(U,\epsilon)$ and the absolute Gaussian supremum satisfy
\[
 \log N(U,\epsilon)\le 2d\log(400p/\epsilon)
 \quad(0<\epsilon\le1),\qquad
 \E\sup_{u\in U}|\langle g,u\rangle|
 \le a_{d,p}:=100\sqrt{d\log(1000(p+1))}
\]
for $g\sim N(0,I_m)$. In particular, the same bounds hold when a linear map is applied to $F$ before the normalization.
\end{lemma}

\begin{proof}
\emph{Covering number.} Take $M\ge2$ points of $U$ that are pairwise at least $\epsilon$ apart. A Gaussian hyperplane separates a given pair $u,v$ with probability $\arccos(\langle u,v\rangle)/\pi\ge\|u-v\|/\pi$. With $J=\max\{d,\lceil3\pi\epsilon^{-1}\log M\rceil\}$ independent hyperplanes, the expected number of pairs with identical sign codes is at most $\binom M2e^{-J\epsilon/\pi}<1$. The $M$ points therefore admit $M$ distinct strict sign patterns of $J$ real polynomials, each of degree at most $p$ in $d$ variables. The bound of \citet{warren1968} on the number of strict sign patterns gives $M\le(4epJ/d)^d$. If $J=d$, the conclusion follows immediately. Otherwise $J\le11\epsilon^{-1}\log M$, so that $z=(\log M)/d$ satisfies $z\le\log(120pz/\epsilon)$. For $z\ge2$, we use $\log z\le z/2$. The cases $z<2$ and $z\ge2$ both give $z\le2\log(400p/\epsilon)$. Since a maximal separated set is a covering set, this proves the first bound.

\emph{Gaussian supremum.} Choose $2^{-j}$-nets $V_j$ of $U\cup(-U)$ for $j\ge0$, and put $a_p=\log(1000(p+1))$. The entropy bound gives $\log|V_j|\le3d(a_p+j)$. Successive approximations differ by at most $3\cdot2^{-j}$. Using $\E\max_{i\le N}g_i\le v\sqrt{2\log N}$ for centered Gaussian variables with variances at most $v^2$, first on $V_0$ and then on the at most $|V_j|\,|V_{j-1}|$ adjacent pairs, yields
\[
 \E\sup_{u\in U}|\langle g,u\rangle|
 \le \sqrt{6da_p}+
       3\sum_{j=1}^\infty 2^{-j}\sqrt{12d(a_p+j)}
 \le 100\sqrt{da_p}.
\]
The telescoping limit holds in expectation, since its remainder after level $j$ is bounded by $2^{-j}\|g\|$ in the finite-dimensional range of the map.
\end{proof}

\paragraph{Feature expansion.}
For length scales $\ell_j>0$, set
\[
 \chi(x)=\exp\Bigl(-\frac12\sum_{j=1}^d \frac{x_j^2}{\ell_j^2}\Bigr),
 \qquad
 \psi_\alpha(x)=\chi(x)\prod_{j=1}^d
             \frac{(x_j/\ell_j)^{\alpha_j}}{\sqrt{\alpha_j!}},
 \qquad \alpha\in\mathbb N_0^d .
\]
The power series of the exponential function gives $k(x,y)=\sum_\alpha\psi_\alpha(x)\psi_\alpha(y)$. With $\varrho=\sum_j\ell_j^{-2}$, define
\begin{equation}
 \vartheta_p=\sum_{i>p}\binom{i+d-1}{d-1}^{1/2}
                  \frac{\varrho^{i/2}}{\sqrt{i!}} .
 \label{aw:tail}
\end{equation}
Note that $\varrho=\sum_j\sup_{x\in\X}(x_j/\ell_j)^2$. The Cauchy--Schwarz and multinomial inequalities at each total degree give $\sum_{|\alpha|>p}\|\psi_\alpha\|_\infty\le \vartheta_p$. Under a fixed nonsingular linear rescaling $\Lambda$ of the coordinates, the same expansion holds with $x_j/\ell_j$ replaced by $(\Lambda x)_j$ and with $\varrho=\sum_j\sup_{x\in\X}|(\Lambda x)_j|^2$. The ratio of consecutive summands of \eqref{aw:tail} is $\sqrt{\varrho(i+d)}/(i+1)$, so that Stirling's bound gives
\begin{equation}
 \log \vartheta_p\le-\tfrac12p\log p+O(p),
 \label{aw:stirling}
\end{equation}
where the constant in $O(p)$ depends on $d$ and the length scales. In particular, the expansion $f(x)=\sum_\alpha\psi_\alpha(x)\xi_\alpha$ with independent standard normal coefficients $\xi_\alpha$ converges absolutely and uniformly, almost surely and in expected supremum norm.

\paragraph{Truncation at degree $p$.}
Write $f=f_{\le p}+f_{>p}$ for the terms of total degree at most $p$ and the remaining tail, and use a superscript ${}^{\circ}$ to denote centering at the conditional mean given $H$. By \eqref{aw:floor}, each conditional variance of a coefficient is at most one. The triangle inequality, the absolute first moment of a centered normal variable, and the conditional $L^2$ norm give
\[
 \E_H\|f_{>p}^\circ\|_\infty\le\sqrt{2/\pi}\,\vartheta_p,\qquad
 \sup_{x\in\X}\sqrt{\E_H|f_{>p}^\circ(x)|^2}\le \vartheta_p,\qquad
 \sqrt{\E_H|f_{\le p}^\circ(x)|^2}\le \sigma_H(x)+\vartheta_p .
\]
The last inequality retains the covariance between the two components after conditioning. The conditional law of $f_{\le p}^\circ$ has the form $\chi(x)\langle F_H(x),g\rangle$ with a standard normal vector $g$, where $F_H$ is the vector of the monomials of total degree at most $p$ transformed by the square root of the conditional covariance matrix of their coefficients. Its coordinates are polynomials of degree at most $p$. The conditional standard deviation of $f_{\le p}^\circ(x)$ equals $\chi(x)\|F_H(x)\|$, which is positive by \eqref{aw:floor} and the coefficient of degree zero. We decompose
\[
 Z_H(x)=\frac{f_{\le p}^\circ(x)}{\chi(x)\|F_H(x)\|}\cdot\frac{\chi(x)\|F_H(x)\|}{\sigma_H(x)}+\frac{f_{>p}^\circ(x)}{\sigma_H(x)} .
\]
By Lemma~\ref{aw:poly}, the first factor has an expected absolute supremum of at most $a_{d,p}$. By the preceding display and \eqref{aw:floor}, the second factor is at most $1+\vartheta_p/s_n$, and the expected supremum of the last term is at most $\sqrt{2/\pi}\,\vartheta_p/s_n$. Therefore,
\begin{equation}
 \E_H W_H
 \le a_{d,p}+\bigl(a_{d,p}+\sqrt{2/\pi}\bigr)\vartheta_p/s_n .
 \label{aw:se-upper}
\end{equation}

\paragraph{Choice of the degree.}
A deterministic calibration that is valid for every $n\ge0$ is
\begin{equation}
 p(n)=\min\{p\ge1:(1+a_{d,p})\vartheta_p\le s_n\},\qquad
 b_n=1+a_{d,p(n)} .
 \label{aw:calibration}
\end{equation}
By \eqref{aw:stirling}, a constant multiple of $\log n/\log\log n$ suffices as the degree in \eqref{aw:calibration} for all sufficiently large $n$. Combining \eqref{aw:borell} and \eqref{aw:se-upper} proves
\[
 \E_HW_H\le b_n,\qquad b_n^2=O(\log\log(e^e+n)),\qquad \Prob_H(W_H>b_n+u)\le e^{-u^2/2}\quad(u\ge0)
\]
for every history $H$ with $n$ observations. The truncation at degree $p$ is a device of the analysis only, and these bounds concern the full posterior.

\subsection{Upper Bound for \texorpdfstring{\Matern{}}{Matern} Kernels}
\label{aw:matern}

Choose $0<\theta<\min(\nu,1)$. The spectral density $S$ of a \Matern{} kernel has a finite moment of order $2\theta$. With the spectral features $\psi(x)(\omega)=e^{i\omega\cdot x}$ in $L^2(S\,d\omega)$, we therefore have $\|\psi(x)-\psi(y)\|\le C_\theta\|x-y\|^\theta$. For vectors of norm at least $s_n$, the normalization is $2/s_n$-Lipschitz. It follows from \eqref{aw:floor} that the canonical distance $d_H$ of the standardized posterior error satisfies
\[
 d_H(x,y)\le\min\{2,\,2C_\theta\|x-y\|^\theta/s_n\}.
\]
Covering the cube by a Euclidean net and adding the zero vector to the index set gives, for $0<u\le2$, the entropy bound
\[
 \log N(u)\le
 \log 2+d\log\Bigl(1+C_d
             \bigl(2C_\theta/(s_nu)\bigr)^{1/\theta}\Bigr).
\]
Increasing $C_d$ accommodates the coarse scales and the rounding of the net. Dudley's entropy integral \citep{adler2007} bounds $\E_H W_H$ by a universal constant times the integral of the square root of this expression over $(0,2)$. Since the integral of $\sqrt{\log(2/u)}$ over $(0,2)$ is finite and $\log(1/s_n)=\tfrac12\log(1+n/\lambda)$, this yields $\E_HW_H=O(\sqrt{\log(e+n)})$ uniformly over all designs with $n$ points.

\subsection{Lower Bounds and Proof of Theorem~\ref{thm:width}}
\label{aw:lattice}

\paragraph{Step 1: Eigenvalues of the grid Gram matrix.}
Fix an integer $q\ge2$, and place $m=q^d$ sites $z_j=j/q$ with $j\in\{0,\ldots,q-1\}^d$. For their prior Gram matrix $K$ and any real coefficients $a_j$,
\begin{align}
 a^\top K a
 &=\int_{\R^d}\Bigl|\sum_j a_j e^{i\omega\cdot z_j}\Bigr|^2
                      S(\omega)\,d\omega \notag\\
 &\ge (2\pi q)^d\inf_{\omega\in[-\pi q,\pi q]^d}S(\omega)\,
                       \|a\|^2 .
 \label{aw:nyquist}
\end{align}
The last step follows from the orthogonality of the distinct lattice exponentials on the integration box $[-\pi q,\pi q]^d$. For the \Matern{} spectral density, which is proportional to $(2\nu/\ell^2+\|\omega\|^2)^{-\nu-d/2}$, this gives $\lambda_{\min}(K)\ge c' q^{-2\nu}$. For the Gaussian spectral density of the SE kernel, it gives $\lambda_{\min}(K)\ge c' q^d e^{-Cq^2}$. A fixed linear rescaling of the coordinates only changes the constants.

\paragraph{Step 2: Posterior correlations under replication.}
Observe site $j$ either $\lfloor n/m\rfloor$ or $\lceil n/m\rceil$ times, with counts $r_j$ that total $n$. Conditionally on the values of $f$ at the sites, the site averages are independent noisy observations with variances $\lambda/r_j$. Thus the posterior covariance matrix at the sites is
\[
 (K^{-1}+\Delta)^{-1}
 =\Delta^{-1/2}(I+\Xi)^{-1}\Delta^{-1/2},\qquad
 \Delta=\operatorname{diag}(r_j/\lambda),\quad
 \Xi=\Delta^{-1/2}K^{-1}\Delta^{-1/2}.
\]
For $n\ge2m$, we have $\|\Xi\|\le2\lambda m/(n\lambda_{\min}(K))$. Choose $q=\lfloor n^{1/(2\nu+d)}/\log n\rfloor$ for a \Matern{} kernel, and $q=\lfloor c_0\sqrt{\log n}\rfloor$ with $Cc_0^2<1$ for the SE kernel. Then $m\to\infty$ and $\|\Xi\|=o(1)$ in either case. In particular, $(I+\Xi)^{-1}=I+o(1)$ in operator norm. The coordinatewise normalization cancels the diagonal factors $\Delta^{-1/2}$, so that the off-diagonal entries of the resulting correlation matrix are bounded above by some $0\le\rho_n=o(1)$.

\paragraph{Step 3: Maximum over the sites.}
The Gaussian comparison inequality of Slepian \citep{adler2007} bounds the expected maximum of the standardized posterior errors at the sites from below by that of $\sqrt{\rho_n}\,g_0+\sqrt{1-\rho_n}\,g_j$, $j=1,\ldots,m$, where $g_0,\ldots,g_m$ are independent standard normal variables. The latter expectation is $\sqrt{1-\rho_n}\,\E\max_{j\le m}g_j=(1-o(1))\sqrt{2\log m}$. Since the posterior width dominates the maximum over the sites, we obtain $w_{\mat,\nu}(n)=\Omega(\sqrt{\log n})$ and $w_{\se}(n)=\Omega(\sqrt{\log\log n})$.

\paragraph{Step 4: Conclusion.}
Together with the upper bounds of Appendices~\ref{aw:se} and~\ref{aw:matern}, Step~3 proves the orders of $w_{\se}(n)$ and $w_{\mat,\nu}(n)$ in Theorem~\ref{thm:width}. The tail bound \eqref{eq:wtail} follows from \eqref{aw:borell} and $\E_HW_H\le w_k(n)$. Integrating \eqref{aw:borell} gives the upper bounds on $\E_H W_H^2$, and Jensen's inequality on the witnessing designs gives the matching lower bounds. This completes the proof of Theorem~\ref{thm:width}.

\paragraph{Distinct query points.}
The lower bounds also hold when the $n$ query points have to be distinct but may approach one another arbitrarily closely. Fix $n$ and keep the sites $z_j$ fixed. Move the replicated observations to distinct points of $\X$ that converge to the original sites. The positive noise variance ensures that the posterior covariance matrix at the sites and its correlation matrix depend continuously on these points. Couple the finite-dimensional vectors of posterior errors by applying the square roots of their covariance matrices to a common standard normal vector. The expected maximum over the sites is continuous under this coupling. Hence a sufficiently small perturbation retains, for instance, half of the lower bound for each sufficiently large $n$.

\subsection{Proof of Corollary~\ref{cor:band}}
\label{aw:band}

For a history $H$ and $0<\eta<1$, let $c_H(\eta)=\inf\{u\ge0:\Prob_H(W_H\le u)\ge1-\eta\}$. A coefficient $c\ge0$ gives an upper posterior band with coverage at least $1-\eta$ at the history $H$ exactly when $\Prob_H(W_H\le c)\ge1-\eta$. Hence $c_k(n,\eta)$ is the supremum of $c_H(\eta)$ over all designs with $n$ points.

Let $0<\eta\le1/4$. By \eqref{aw:borell},
\[
 c_H(\eta)\le\E_HW_H+\sqrt{2\log(1/\eta)} .
\]
At the same time, $c_H(\eta)$ is at least the $1-\eta$ quantile of the standard normal distribution, which follows by restricting the supremum to a single point. This yields a lower bound of the form $c\sqrt{\log(1/\eta)}$ on this range of $\eta$. The lower-tail inequality in \eqref{aw:borell} also gives $c_H(\eta)\ge\E_H W_H-\sqrt{2\log 2}$. Taking the supremum over the designs, Theorem~\ref{thm:width} and $\max(u,v)\ge(u+v)/2$ give
\[
 c_k(n,\eta)=\sup_{x_{1:n}\in\X^n} c_H(\eta)
 \asymp w_k(n)+\sqrt{\log(1/\eta)}
 \qquad (0<\eta\le1/4),
\]
with constants that do not depend on $n$ and $\eta$. For bounded $n$, the single-point lower bound absorbs the additive constant. This proves Corollary~\ref{cor:band}.

\subsection{Proof of Proposition~\ref{prop:ball-width}}
\label{aw:ball}

Throughout this proof, all $n$ queries lie in $B(z,r)\cap\X$, and the constants do not depend on $n$, $z$, and $r$. We write $\xi$ for the isonormal process on the feature space of Appendix~\ref{aw:cov}, so that $Z_H(x)=\xi(\Sigma_H^{1/2}\psi(x))/\sigma_H(x)$, and $L_n=\log(e+n)$. We use repeatedly that the conditional expectation of the positive supremum of $Z_H$ over any nonempty subset of $\X$ is at least $1/\sqrt{2\pi}$, which follows by restricting the supremum to one point. The kernel is the SE kernel throughout.

\paragraph{Step 1: Features centered at $z$.}
Let $\Lambda$ be the invertible matrix for which the SE kernel is $k(x,y)=\exp(-\|\Lambda(x-y)\|^2/2)$, write $u=\Lambda(x-z)$, and let $R=\max\{1,\|\Lambda\|\sqrt d\}$, so that $\|u\|\le R$ on $\X$. Consider the feature map
\[
 \psi(x)=e^{-\|u\|^2/2}\bigoplus_{j\ge0}\frac{u^{\otimes j}}{\sqrt{j!}},
\]
where the tensor power of order zero equals one and the tensor powers carry their usual inner products. Its inner products equal $k(x,y)$ by the exponential series. For an integer $p\ge1$, let $\Pi_p$ be the orthogonal projection onto the tensor orders $j\ge p$. At a design point $x_i\in B(z,r)$,
\[
 \|\Pi_p\psi(x_i)\|^2\le\frac{(\|\Lambda\|r)^{2p}}{p!},
\]
which follows by summing the tail of the exponential series and using $(p+j)!\ge p!\,j!$. Set $\varkappa_p^2=1+\lambda^{-1}n(\|\Lambda\|r)^{2p}/p!$. For a point $x$ with $\Pi_p\psi(x)\ne0$, let $v=\Pi_p\psi(x)/\|\Pi_p\psi(x)\|$. The definition of $\Sigma_H$ gives $\langle v,\Sigma_H^{-1}v\rangle\le\varkappa_p^2$, and the Cauchy--Schwarz inequality applied to $\langle\Sigma_H^{1/2}\psi(x),\Sigma_H^{-1/2}v\rangle$ yields
\begin{equation}\label{aw:ball-se}
 \|\Pi_p\psi(x)\|\le\varkappa_p\,\sigma_H(x),\qquad
 \|\Sigma_H^{1/2}(I-\Pi_p)\psi(x)\|\le(1+\varkappa_p)\,\sigma_H(x).
\end{equation}
The first inequality also holds when $\Pi_p\psi(x)=0$, and the second follows from the first, the triangle inequality, and $\Sigma_H\preceq I$. Both inequalities hold at every $x\in\X$, including the points outside the ball.

\paragraph{Step 2: Gaussian suprema of the two components.}
We decompose
\[
 Z_H(x)=\frac{\xi\bigl(\Sigma_H^{1/2}(I-\Pi_p)\psi(x)\bigr)}{\sigma_H(x)}+\frac{\xi\bigl(\Sigma_H^{1/2}\Pi_p\psi(x)\bigr)}{\sigma_H(x)} .
\]
For the first term, the directions of $\Sigma_H^{1/2}(I-\Pi_p)\psi(x)$ form, after cancellation of the common scalar factor, a normalized polynomial image of degree at most $p-1$ in a finite-dimensional space. Lemma~\ref{aw:poly} with the degree $\max(1,p-1)$ and \eqref{aw:ball-se} bound the expected absolute supremum of the first term by $C_d(1+\varkappa_p)\sqrt{\log(2+p)}$.

For the second term, write $u=ws$ with $0<w\le R$ and $s$ on the unit sphere. The direction of $\Pi_p\psi(x)$ is the normalization of
\[
 \bigoplus_{j\ge0}c_jw^j s^{\otimes(p+j)},\qquad
 c_j=\sqrt{p!/(p+j)!}\le1/\sqrt{j!}.
\]
The norm of this vector is at least one, so that the normalization is $2$-Lipschitz on these vectors. Before the normalization, the difference of the vectors at $(w,s)$ and $(w',s')$ is bounded by $C_R(|w-w'|+(p+1)\|s-s'\|)$. The radial part of this bound uses $\sum_{j\ge1}jR^{j-1}/\sqrt{j!}<\infty$, and the angular part uses $\|s^{\otimes k}-(s')^{\otimes k}\|\le k\|s-s'\|$ and $\sum_{j\ge0}(j+1)R^j/\sqrt{j!}<\infty$. The parametrization extends to $w=0$ for each $s$, although $\Pi_p\psi(z)=0$. A Euclidean net of the product of $[0,R]$ and the unit sphere therefore gives a covering number of the set of directions of at most $(C_{d,R}(p+1)/\epsilon)^{d+1}$ for $0<\epsilon\le1$, and the contraction $\Sigma_H^{1/2}$ preserves this bound for the image of the set, which lies in the unit ball. The dyadic summation over nets in the proof of Lemma~\ref{aw:poly}, applied to the union of the image and its negative, bounds the expected absolute supremum of $\xi$ over the image by $C_{d,R}\sqrt{\log(2+p)}$. Indeed, the increments between the nets of the levels $j-1$ and $j$ have norm at most $3\cdot2^{-j}$, and the logarithm of their number is at most $C_{d,R}(\log(2+p)+j)$. Multiplying by $\|\Pi_p\psi(x)\|/\sigma_H(x)\le\varkappa_p$ bounds the second term. Hence, for every $p\ge1$,
\begin{equation}\label{aw:ball-se-upper}
 \E_HW_H\le C_{d,R}(1+\varkappa_p)\sqrt{\log(2+p)} .
\end{equation}

\paragraph{Step 3: Upper bound.}
Let $c_\Lambda=2+2\log\max(1,\|\Lambda\|)$. If $\log(e/r)\ge c_\Lambda$, then $\log(1/(\|\Lambda\|r))\ge\log(e/r)/2$. Choose $p=\max\{1,\lceil L_n/\log(e/r)\rceil\}$. Then $n(\|\Lambda\|r)^{2p}\le ne^{-p\log(e/r)}\le1$, hence $\varkappa_p^2\le1+1/\lambda$, and \eqref{aw:ball-se-upper} gives
\[
 \E_HW_H\le C\sqrt{\log\Bigl(2+\frac{L_n}{\log(e/r)}\Bigr)} .
\]
If $1\le\log(e/r)<c_\Lambda$, the bound $\E_HW_H\le b_n$ of Appendix~\ref{aw:se} gives the same order, because $c_\Lambda$ is a fixed constant. This proves the upper bound. For $r\le n^{-a}$ with a fixed $a>0$, the ratio $L_n/\log(e/r)$ is bounded, so that $\E_HW_H=O(1)$ for every design in the ball. Together with the lower bound $1/\sqrt{2\pi}$, this proves the last assertion of the proposition.

\paragraph{Step 4: A matching replicated design.}
In the first coordinate, choose the direction from $z$ toward the more distant face of the cube. The segment of length $r/2$ from $z$ in this direction lies in $B(z,r)\cap\X$, and its image under $\Lambda$ has the length $\bar r=r\|\Lambda e_1\|/2$. For an integer $q\ge2$, place $q$ equally spaced sites on the segment, with the coordinates $u_i=\bar r\,i/(q-1)$, $0\le i<q$, along the transformed segment. The restriction of the SE kernel to the segment is the one-dimensional SE kernel with unit length scale in these coordinates. With the Vandermonde matrix $\mathcal V=[u_i^j]_{0\le i,j<q}$, the first $q$ scalar features of this kernel at the sites form the matrix $\operatorname{diag}(e^{-u_i^2/2})\,\mathcal V\operatorname{diag}(1/\sqrt{j!})$. The prior Gram matrix $K$ of the sites therefore satisfies
\[
 \lambda_{\min}(K)\ge
       e^{-\bar r^2}\bigl[(q-1)!\,\|\mathcal V^{-1}\|^2\bigr]^{-1}.
\]
Column $i$ of $\mathcal V^{-1}$ contains the coefficients of the $i$th Lagrange polynomial of the sites. The sum of the absolute values of the coefficients of its numerator is at most $(1+\bar r)^{q-1}$, and its denominator has the magnitude $(\bar r/(q-1))^{q-1}i!\,(q-1-i)!\ge(\bar r/(2e))^{q-1}$. It follows that $\|\mathcal V^{-1}\|\le\sqrt q\,[2e(1+\bar r)/\bar r]^{q-1}$ and
\[
 \lambda_{\min}(K)\ge \exp\bigl\{-C q\,[\log(e q)+\log(e/r)]\bigr\}.
\]

Choose $q=\lfloor cL_n/(\log(e/r)+\log(eL_n))\rfloor$ with a sufficiently small constant $c>0$ that depends only on the kernel. Whenever $q\ge2$ and $n$ is sufficiently large, we have $q\le L_n$ and $\lambda_{\min}(K)\ge e^{-L_n/2}$. Replicate the $n$ observations over the $q$ sites as in Step~2 of Appendix~\ref{aw:lattice}. The norm of the matrix $\Xi$ there is $O(\lambda qe^{L_n/2}/n)=o(1)$, uniformly in $r$, and Step~3 of that appendix bounds the conditional expectation of the maximum of the standardized posterior errors at the sites below by $c'\sqrt{\log q}$. To compare the orders, set $y=L_n/\log(e/r)$. Since $\log(e/r)\ge1$ and $\log(e\log(e/r))\le\log(e/r)$,
\[
 \frac{L_n}{\log(e/r)+\log(eL_n)}
 \ge \frac{y}{2+\log_+y}.
\]
For sufficiently large $y$, this gives $\log q\ge c''\log(2+y)$. When $y$ is bounded, and for bounded $n$ after a change of the constants, the one-point lower bound $1/\sqrt{2\pi}$ suffices. This proves the lower bound and completes the proof.

\section{Proofs for Sections~\ref{sec:coef} and~\ref{sec:conditions}}\label{ac:section}

This appendix proves Lemma~\ref{lem:moments} and verifies the claims of Remark~\ref{rem:analytic}. The proof of the lemma also covers \Matern{} kernels, for which its conclusions are used in Section~\ref{sec:matern}. As in Section~\ref{sec:conditions}, we write $\mu=\mu_{t-1}$ and $\sigma=\sigma_{t-1}$ at a fixed round $t$.

\subsection{Proof of Lemma~\ref{lem:moments}}\label{ac:moments}
Throughout this proof, $b_n$ denotes a nondecreasing deterministic upper bound on $w_k(n)$ of the order in Theorem~\ref{thm:width}, as in Remark~\ref{rem:analytic}. For example, $b_n=\max_{0\le j\le n}w_k(j)$ is such an envelope by the upper bounds in Theorem~\ref{thm:width}. Thus $b_n^2=O(\log\log(e^e+n))$ for the SE kernel and $b_n^2=O(\log(e+n))$ for \Matern{} kernels, and in both cases there is a constant $C$ such that $b_{t-1}\le C\sqrt{\log(e+T)}$ for all $t\le T$.

\paragraph{Step 1: Moments and tails of the posterior width.}
Fix $t\le T$. Conditionally on $H_{t-1}$, the variable $W_t$ has the law of the posterior width at a history with $t-1$ observations. By \eqref{eq:wtail}, $\Prob(W_t>b_{t-1}+u\mid H_{t-1})\le e^{-u^2/2}$ for $u\ge0$. Since $W_t\le b_{t-1}+(W_t-b_{t-1})_+$, we have $W_t^2\le2b_{t-1}^2+2(W_t-b_{t-1})_+^2$ and $W_t^4\le8b_{t-1}^4+8(W_t-b_{t-1})_+^4$, and integrating the tail bound gives
\begin{align}
 \E[W_t^2\mid H_{t-1}]&\le2b_{t-1}^2+2\int_0^\infty2u\,e^{-u^2/2}\,du=2b_{t-1}^2+4, \label{ac:w2}\\
 \E[W_t^4\mid H_{t-1}]&\le8b_{t-1}^4+8\int_0^\infty4u^3e^{-u^2/2}\,du=8b_{t-1}^4+64, \label{ac:w4}\\
 \E[(W_t-c)_+\mid H_{t-1}]&\le\int_{c-b_{t-1}}^\infty e^{-u^2/2}\,du\le\sqrt{\pi/2}\;e^{-(c-b_{t-1})^2/2}\qquad(c\ge b_{t-1}). \label{ac:wtail}
\end{align}
The last inequality follows by shifting the integration variable by $c-b_{t-1}\ge0$ and using $(u+c-b_{t-1})^2\ge u^2+(c-b_{t-1})^2$.

\paragraph{Step 2: \PW{}.}
Lemma~\ref{lem:bonus} gives the bonus condition \eqref{eq:cond-bonus} with $Q_t=W_t$ and $C_0=0$. By \eqref{ac:w2}, $M_T\le\sum_{t=1}^T(2b_{t-1}^2+4)$, which is $O(T\log\log T)$ for the SE kernel and $O(T\log T)$ for \Matern{} kernels. Since $b_n$ is nondecreasing, \eqref{ac:w4} gives $S_T^4\le8b_{T-1}^4+64$, so that $S_T=O(\sqrt{\log\log T})$ for the SE kernel and $S_T=O(\sqrt{\log T})$ for \Matern{} kernels. For the tail condition, let $A\ge C+2$ and $c=A\sqrt{\log(e+T)}$. Then $c-b_{t-1}\ge2\sqrt{\log(e+T)}$, and \eqref{ac:wtail} gives $\E(Q_t-c)_+\le\sqrt{\pi/2}\,(e+T)^{-2}$ for every $t\le T$. Summing over the rounds proves \eqref{eq:capmain}. This proves part~(i), together with the corresponding statement for \Matern{} kernels.

\paragraph{Step 3: Tails of the first derivatives for smooth kernels.}
For the rest of this proof, let the kernel be the SE kernel or a \Matern{} kernel with $\nu>2$, and let $\Gamma_1=\max_{j\le d}\sup_{x\in\X}|\partial_jf(x)|$. Step~1 of Appendix~\ref{al:occupancy} gives continuous Gaussian first derivatives on $\X$, also under the fixed linear rescalings of the coordinates that Section~\ref{sec:kernels} allows. The Borell--TIS inequality \citep[Theorem~2.1.1]{adler2007}, applied to each derivative and to its negative, therefore gives constants $a_\partial\ge1$ and $b_\partial>0$ such that
\begin{equation}\label{ac:tails}
 \Prob\Bigl(\sup_{x\in\X}|\partial_j f(x)|>u\Bigr)
 \le a_{\partial}\exp\bigl[-(u/b_{\partial})^2\bigr]\qquad(j\le d,\ u>0),
\end{equation}
and $\E\Gamma_1<\infty$. This is the condition on the derivatives of the sample paths under which the continuous-domain schedules \eqref{eq:ucb-schedule} and \eqref{eq:irgp-schedule} are defined \citep{srinivas2010gaussian,takeno2025regret}. We increase $b_\partial$ if necessary, so that the constants $\bar m_\eta$ and $\bar m$ of these schedules are at least two.

\paragraph{Step 4: IRGP-UCB.}
We present the discretization argument of \citet[Appendix~A.4]{takeno2025regret} in the form that \eqref{eq:cond-bonus} requires. Let $m_t=\lfloor\bar m\,t^2\rfloor$, and let $\X_t$ be the Cartesian product of the midpoints of the $m_t$ equal subintervals of each axis. These grids are used only in the proof. For a measurable maximizer $x^\star$ of $f$, let $[x^\star]_t$ be its nearest point in $\X_t$ under a fixed tie rule. By \eqref{ac:tails} and a union bound over the coordinates, $\Prob(\Gamma_1>b_\partial u)\le\min\{1,d\,a_\partial e^{-u^2}\}$, and splitting the tail integral at $\sqrt{\log(d\,a_\partial)}$ gives $\E\Gamma_1\le b_\partial(\sqrt{\log(d\,a_\partial)}+\sqrt\pi/2)=\bar m/d$. Since $m_t\ge\bar m\,t^2/2$ and the distance in each coordinate is at most $1/(2m_t)$,
\[
 \E\bigl[f^\star-f([x^\star]_t)\bigr]\le\frac{d\,\E\Gamma_1}{2m_t}\le\frac{d\,\E\Gamma_1}{\bar m\,t^2}\le t^{-2}.
\]
Next, fix a history $H_{t-1}$ and apply \eqref{eq:dominance} to the standardized posterior errors on the finite set $\X_t$. Since $|\X_t|=m_t^d\le(\bar m\,t^2)^d$, the coefficient $Q_t$ of the schedule \eqref{eq:irgp-schedule} stochastically dominates the positive part of their maximum over $\X_t$. The comparison \eqref{eq:pathwise} on $\X_t$ and the monotonicity of $U_{H_{t-1}}$ in its coefficient therefore give
\[
 \E\bigl[\max_{x\in\X_t}f(x)\mid H_{t-1}\bigr]
 \le \E\bigl[U_{H_{t-1}}(Q_t)\mid H_{t-1}\bigr].
\]
Given $H_{t-1}$ and $Q_t$, the query $X_t$, which maximizes the UCB over the whole domain, is fixed, and the conditional mean of $f(X_t)$ is $\mu(X_t)$. Hence $\E[\max_{x\in\X_t}f(x)-f(X_t)\mid H_{t-1}]\le\E[Q_tv_t\mid H_{t-1}]$. Adding the grid error and summing over the rounds gives \eqref{eq:cond-bonus} with $C_0=\pi^2/6$.

The squared coefficient is $Q_t^2=s_t+2E_t$ with the deterministic shift $s_t=2d\log(\bar m\,t^2)-2\log2$, which is nonnegative and of order $\log(e+t)$. Since $\E E_t=1$ and $\E E_t^2=2$, we have $\E Q_t^2=s_t+2$ and $\E Q_t^4=s_t^2+4s_t+8$. Hence $M_T=O(T\log T)$ and $S_T=O(\sqrt{\log T})$. Moreover, $Q_t\le\sqrt{s_t}+\sqrt{2E_t}$ and $\Prob(\sqrt{2E_t}>u)=e^{-u^2/2}$ for $u\ge0$, so that the tail condition \eqref{eq:capmain} follows as in Step~2.

\paragraph{Step 5: Classical GP-UCB.}
The following argument follows the BCR analysis of GP-UCB by \citet[Theorem~B.1(ii)]{takeno2023randomized}, but it keeps the exploration bonus in the form that \eqref{eq:cond-bonus} requires. Let $Q_t$ be the coefficient of the deterministic schedule \eqref{eq:ucb-schedule}, and define the grids $\X_t$ and the points $[x^\star]_t$ as in Step~4 with $m_t=\lfloor\bar m_\eta t^2\rfloor$. Since $m_t\ge\bar m_\eta t^2/2$ and the distance in each coordinate is at most $1/(2m_t)$,
\begin{equation}\label{ac:ucb-grid}
 \E\bigl[f^\star-f([x^\star]_t)\bigr]
 \le \frac{d\,\E\Gamma_1}{2m_t}
 \le \frac{d\,\E\Gamma_1}{\bar m_\eta t^2}.
\end{equation}
Next, write $u_t(x)=\mu_{t-1}(x)+Q_t\sigma_{t-1}(x)$. For each deterministic $x\in\X_t$, the conditional Gaussianity of $f(x)$ and $\sigma_{t-1}(x)\le1$ give
\[
 \E\bigl[(f(x)-u_t(x))_+\mid H_{t-1}\bigr]
 =\sigma_{t-1}(x)\bigl\{\varphi(Q_t)-Q_t\Phi(-Q_t)\bigr\}
 \le\varphi(Q_t).
\]
The point $[x^\star]_t$ depends on $f$, and we bound its excess over the UCB by the sum of the positive excesses at all points of the grid. Since $|\X_t|=m_t^d\le(\bar m_\eta t^2)^d$, the schedule \eqref{eq:ucb-schedule} yields
\begin{equation}\label{ac:ucb-excess}
 \E\bigl[f([x^\star]_t)-u_t([x^\star]_t)\bigr]
 \le m_t^d\,\varphi(Q_t)
 \le \frac{3\eta}{2\pi^2\sqrt{2\pi}}\,t^{-2}.
\end{equation}
Finally, the selection of the query over $\X$ gives $u_t([x^\star]_t)\le u_t(X_t)$, and since $X_t$ is determined by $H_{t-1}$, we have $\E[u_t(X_t)-f(X_t)\mid H_{t-1}]=Q_tv_t$. Decomposing the gap $f^\star-f(X_t)$ through $f([x^\star]_t)$, $u_t([x^\star]_t)$, and $u_t(X_t)$, and summing \eqref{ac:ucb-grid} and \eqref{ac:ucb-excess} over the rounds, gives \eqref{eq:cond-bonus} with
\[
 C_0=\frac{\pi^2}{6}\Bigl(\frac{d\,\E\Gamma_1}{\bar m_\eta}
                +\frac{3\eta}{2\pi^2\sqrt{2\pi}}\Bigr).
\]
The schedule satisfies $Q_t^2=Q_1^2+4(d+1)\log t$. For every $t\le T$, we therefore have $Q_t\le A\sqrt{\log(e+T)}$ with $A=\sqrt{Q_1^2+4(d+1)}$, so that \eqref{eq:capmain} holds with $C_1=0$. Moreover,
\[
  M_T=TQ_1^2+4(d+1)\log(T!)=O(T\log T),
\]
and $Q_t^4\le A^4\log^2(e+T)$ for $t\le T$ gives $S_T=O(\sqrt{\log T})$. This proves part~(ii), together with the corresponding statement for \Matern{} kernels with $\nu>2$, and completes the proof of Lemma~\ref{lem:moments}.

\subsection{Analytic Calibrations}\label{ac:conditions}
Conditionally on $H_{t-1}$, draw $E_t$ from the unit exponential law independently of $(f,G_t)$ and consider the two coefficients of Remark~\ref{rem:analytic},
\[
  B_t=b_{t-1}+\sqrt{2E_t}\qquad\text{and}\qquad B_t'=\sqrt{2b_{t-1}^2+4E_t},
\]
with the query $X_t\in\argmax_{x\in\X}\{\mu(x)+B_t\sigma(x)\}$, and analogously for $B_t'$. By \eqref{eq:wtail}, $\Prob(W_t>b_{t-1}+u\mid H_{t-1})\le e^{-u^2/2}=\Prob(\sqrt{2E_t}>u\mid H_{t-1})$, so that $B_t$ stochastically dominates $W_t$ given $H_{t-1}$. Moreover, $B_t\le B_t'$, because $(b+\sqrt{2E})^2\le2b^2+4E$. Since $U_{H_{t-1}}$ is nondecreasing, Lemma~\ref{lem:optimism} gives
\[
  \E[f^\star\mid H_{t-1}]\le\E[U_{H_{t-1}}(W_t)\mid H_{t-1}]\le\E[U_{H_{t-1}}(B_t)\mid H_{t-1}]\le\E[U_{H_{t-1}}(B_t')\mid H_{t-1}].
\]
Both coefficients are conditionally independent of $f$, and Lemma~\ref{lem:bonus} gives \eqref{eq:cond-bonus} with $Q_t=B_t$ or $Q_t=B_t'$ and $C_0=0$. Both coefficients have a second moment of at most $2b_{t-1}^2+4$, and since $\E E_t^2=2$, their fourth moments are at most $\E[(2b_{t-1}^2+4E_t)^2]=4b_{t-1}^4+16b_{t-1}^2+32$. Hence $M_T$ and $S_T$ satisfy the same asymptotic upper bounds as for \PW{}. Both coefficients are also at most $\sqrt2\,b_{t-1}+2\sqrt{E_t}$, and $\Prob(2\sqrt{E_t}>u)=e^{-u^2/4}$ for $u\ge0$. Taking $A\ge\sqrt{2}\,C+3$ with the envelope constant $C$ of Appendix~\ref{ac:moments}, the tail condition \eqref{eq:capmain} follows as in Step~2 there. Consequently, Theorems~\ref{thm:global}, \ref{thm:local}, and~\ref{thm:gradient-local} give the same BCR bounds for the two analytic calibrations as for \PW{}.

\section{Proofs for Sections~\ref{sec:occupancy}--\ref{sec:smooth} and~\ref{sec:matern}}\label{al:sec}

This appendix proves Proposition~\ref{prop:occupancy} and Theorems~\ref{thm:local} and~\ref{thm:gradient-local}. Appendix~\ref{al:occupancy} bounds the expected occupancy of the near-optimal set, Appendix~\ref{al:information} bounds the information gain of a subsequence of queries inside a small cube, and Appendix~\ref{al:summation} combines the two bounds over the gap scales, which proves Theorem~\ref{thm:local}. Appendix~\ref{al:gradient-local} refines the bound for the queries with small gaps and proves Theorem~\ref{thm:gradient-local}. The use of a local information gain builds on the analysis of GP-UCB by \citet{iwazaki2025}. All proofs in this appendix are written for the SE kernel and for \Matern{} kernels with $\nu>2$ simultaneously. The first case gives the results of Sections~\ref{sec:occupancy}--\ref{sec:smooth}, and the second case gives the corresponding parts of Proposition~\ref{prop:matern}.

Throughout this appendix, $g_t=f^\star-f(X_t)$ denotes the gap of the query in round $t$, and we abbreviate
\[
  \LT=\log(e+T),\qquad \DT=\log\log(e^e+T).
\]
We consider an acquisition function that satisfies the coefficient conditions of Definition~\ref{def:conditions} with coefficients $Q_t$, constants $C_0$, $C_1$, and $A$, and cumulative second moment $M_T=\E\sum_{t=1}^TQ_t^2$, that is,
\begin{align}
 \BR_T &\le C_0+\E\sum_{t=1}^T Q_t v_t ,
       \label{al:bonus}\\
 \sum_{t=1}^T \E\bigl(Q_t-A\sqrt{\LT}\bigr)_+ &\le C_1 .
       \label{al:cap}
\end{align}

\subsection{Proof of Proposition~\ref{prop:occupancy}}\label{al:occupancy}
Recall that $\Nopt_u=\{x\in\X:f^\star-f(x)\le u\}$ and that, for a regular partition of $[0,1]^d$ into cubes of side $h$ with $1/h$ an integer, $J_\delta(h)$ counts the cubes whose closures intersect $\Nopt_{2\delta}$. Counting closures is convenient for maximizers on the boundaries of the cells. A query on a face that is shared by several cubes is assigned to one of them by a fixed rule.

\paragraph{Step 1: Regularity of the sample paths.}
Consider the SE kernel or a \Matern{} kernel with $\nu>2$. In both cases, $f$ admits a version with twice continuously differentiable sample paths on $\X$, and $\Gamma=\sup_{y\in\X}\|\nabla^2f(y)\|_{\mathrm{op}}$ has finite moments of every order. To see this for a \Matern{} kernel, choose $0<\theta<\min(1,\nu-2)$. Its spectral density $S$ satisfies $\int\|\omega\|^{4+2\theta}S(\omega)\,d\omega<\infty$. Consequently, the canonical distance of each mean-square second derivative is bounded by $C\|x-y\|^\theta$. Gaussian moment bounds and the Kolmogorov continuity theorem give continuous versions of the second derivatives. Integrating the derivatives along coordinate segments recovers the lower derivatives: the identity holds in mean square by the spectral representation, hence simultaneously on a countable dense collection of segments, and everywhere by continuity. The Gaussian supremum bound on the compact domain gives the asserted moments. The spectral density of the SE kernel has all the moments that are used in this argument. In both cases, the covariance matrix of $\nabla f(z)$ is positive definite, because $S$ is positive on open subsets of $\R^d$, and it does not depend on $z$.

\paragraph{Step 2: A hit forces a small gradient at the center.}
Set $h=1/\lceil\delta^{-1/2}\rceil$, so that $\sqrt\delta/2\le h\le\sqrt\delta$. Fix a cell with center $z$. Let $F$ be the set of the coordinates in which the cell belongs to neither the first nor the last layer of the grid. Each $x$ in the closed cell satisfies $x\pm he_j\in\X$ for $j\in F$. If some such $x$ belongs to $\Nopt_{2\delta}$, both differences $f(x\pm he_j)-f(x)$ are bounded above by $2\delta$, and Taylor's formula gives
\[
 |\partial_jf(x)|\le 2\delta/h+\Gamma h/2,\qquad j\in F .
\]
Moving from $x$ to the center changes the gradient by at most $\Gamma\sqrt d\,h$. Thus, whenever the cell intersects $\Nopt_{2\delta}$,
\begin{equation}
 \|\zeta\|\le C_d h(1+\Gamma),\qquad \zeta=(\partial_j f(z))_{j\in F}.
 \label{al:gradient}
\end{equation}

\paragraph{Step 3: Regression of the Hessian and a small-ball bound.}
Let $|F|\ge1$. Each component of the Hessian admits the Gaussian regression
\[
 \partial_{ij}f(y)=a_{ij}(y)^\top \zeta+\Theta_{ij}(y),\qquad
 a_{ij}(y)=\Var(\zeta)^{-1}\Cov(\zeta,\partial_{ij}f(y)).
\]
The coefficients $a_{ij}(y)$ are bounded uniformly over $y$, $z$, and $F$ by the Cauchy--Schwarz inequality and the positive definiteness of the finitely many submatrices of the covariance matrix of the gradient. The continuous residual field $\Theta=(\Theta_{ij})$ is independent of $\zeta$. With $\Gamma_0=\sup_{y\in\X}\|\Theta(y)\|_{\mathrm{op}}$, we have $\Gamma\le \Gamma_0+C\|\zeta\|$, and $\sup_{z,F}\E \Gamma_0^p<\infty$ for each fixed $p$ by the reverse inequality $\Gamma_0\le \Gamma+C\|\zeta\|$. For sufficiently small $h$, \eqref{al:gradient} therefore implies $\|\zeta\|\le C'h(1+\Gamma_0)$. Conditioning on $\Gamma_0$ and using the uniform bound on the density of $\zeta$ gives
\[
 \Prob(\text{the cell intersects } \Nopt_{2\delta})
 \le C h^{|F|}\,\E(1+\Gamma_0)^{|F|}\le C'h^{|F|} .
\]

\paragraph{Step 4: Counting the cells.}
There are at most $2^{d-|F|}h^{-|F|}$ cells for any particular set $F$. The cells with $F=\emptyset$ contribute at most $2^d$, and for $h$ bounded below the whole grid has a bounded number of cells. Summing over the subsets $F$ of the coordinates proves $\sup_{0<\delta\le1}\E J_\delta(h)<\infty$.

\subsection{Local Information Gain}\label{al:information}
Consider the complex Hilbert space $L^2(S\,d\omega)$ and the spectral features $\psi_x(\omega)=\exp(i\omega^\top x)$, for which $k(x,y)=\langle\psi_x,\psi_y\rangle$. Let $I$ be a set of rounds whose queries belong to a single cube. The following bound holds for every realized sequence of queries and every such set $I$.

\begin{lemma}[Local information gain]\label{al:projection}
Suppose that, for a cube of side $r$, an orthogonal projection $P$ of rank at most $R_0$ satisfies $\sup_{x}\|\psi_x-P\psi_x\|^2\le u(r)$, where the supremum is over the points of the cube. If $I$ is nonempty and $N=|I|$, then
\begin{equation}
 \sum_{t\in I} v_t^2
 \le C_{\lambda,R_0}\,[\LT+N u(r)] .
 \label{al:selected}
\end{equation}
If $\beta>0$ is not an integer and $\int\|\omega\|^{2\beta} S(\omega)\,d\omega<\infty$, one may take $R_0=\binom{d+\lfloor\beta\rfloor}{d}$ and $u(r)=C_\beta r^{2\beta}$.
\end{lemma}

\begin{proof}
Let $K_I$ be the Gram matrix of the selected queries in chronological order. Discarding the observations outside $I$ from each preceding design can only increase the posterior variances at the selected queries. If the posterior variances along this restricted design are $\tilde v_j^2\le1$, successive Schur complements and the concavity of $x\mapsto\log(1+x/\lambda)$ give
\[
 \log(1+1/\lambda)\sum_{t\in I}v_t^2
 \le\sum_{j=1}^N\log(1+\tilde v_j^2/\lambda)
 =\log\det(I_N+\lambda^{-1}K_I).
\]
Split $K_I=K_I^{\parallel}+K_I^{\perp}$ into the positive semidefinite Gram matrices of the projected features $P\psi_x$ and of the residuals $\psi_x-P\psi_x$. Then $\operatorname{rank}(K_I^{\parallel})\le R_0$, $\operatorname{tr}(K_I^{\parallel})\le N$, and $\operatorname{tr}(K_I^{\perp})\le Nu(r)$. Factoring out $I_N+K_I^{\parallel}/\lambda$ and using $\log\det(I_N+D)\le\operatorname{tr}(D)$ for $D\succeq0$ yields
\[
 \log\det(I_N+\lambda^{-1}K_I)
 \le R_0\log(1+N/\lambda)+\lambda^{-1}N u(r).
\]
Since $N\le T$, this proves \eqref{al:selected}. These inequalities are algebraic in the queries. In particular, they hold when the set $I$ is chosen after the entire sample path and the entire sequence of queries have been observed.

For the second claim, project onto the span of the functions $(i\omega)^\alpha e^{i\omega^\top z}$ with $|\alpha|\le\lfloor\beta\rfloor$, where $z$ is the center of the cube. Each of these functions lies in $L^2(S\,d\omega)$. The Taylor polynomial of $e^{i\omega^\top(x-z)}$ of order $\lfloor\beta\rfloor$ belongs to this span after multiplication by $e^{i\omega^\top z}$. For a real number $w$, the remainder of the corresponding Taylor polynomial of $e^{iw}$ is at most $C_\beta |w|^\beta$, by Taylor's inequality for $|w|\le1$ and by the polynomial growth of the remainder for $|w|\ge1$. Integrating the square of this bound with $w=\omega^\top(x-z)$ gives the stated $u(r)$.
\end{proof}

\subsection{Proof of Theorem~\ref{thm:local}}\label{al:summation}
Fix a noninteger $\beta>2$, with $\beta<\nu$ for a \Matern{} kernel, and $\rho\in(1/\beta,1/2)$. Set $\delta_*=T^{-\rho}$.

\paragraph{Step 1: Queries with small gaps.}
Let $I_{\rm near}=\{t\le T:g_t<\delta_*\}$. The queries of these rounds lie in $\Nopt_{2\delta_*}$ and hence in the cells that are counted by $J_{\delta_*}(h)$ for the occupancy grid at the gap scale $\delta_*$, whose side $h$ is at most $\sqrt{\delta_*}$. Apply Lemma~\ref{al:projection} to the selected queries in each nonempty cell. The total number of these queries is at most $T$, and the expected number of the cells is bounded by Proposition~\ref{prop:occupancy}. Since $T\delta_*^\beta\le1$, we obtain
\begin{align}
 \E\sum_{t\in I_{\rm near}}v_t^2
 &\le C\bigl[\LT\,\E J_{\delta_*}(h)+T\delta_*^\beta\bigr]\le C'\LT ,
 \nonumber\\
 \E\sum_{t\in I_{\rm near}}Q_t v_t
 &\le \sqrt{M_T\,C'\LT}.
 \label{al:near}
\end{align}
The second line uses the Cauchy--Schwarz inequality with respect to the product of the counting measure and the joint probability law.

\paragraph{Step 2: Truncation of the coefficients.}
For the remaining rounds, truncate $Q_t$ at $\bar Q=A\sqrt{\LT}$. Since $v_t\le1$, the expected cost $\sum_{t\le T}\E[(Q_t-\bar Q)_+v_t]$ of the truncation is at most $C_1$ by \eqref{al:cap}.

\paragraph{Step 3: Gap groups.}
For $\delta=2^j\delta_*<1$ with $j=0,1,\ldots$, group the rounds with $\delta\le g_t<\min(2\delta,1)$. Add a top group that contains all rounds with $g_t\ge1$ and assign it the gap scale $\delta=1$. Fix $\epsilon=1/16$. In every round of a group, Young's inequality gives
\begin{equation}
 \bar Q v_t\le \epsilon\delta+\frac{\bar Q^2}{4\epsilon\delta}v_t^2 .
 \label{al:young}
\end{equation}
For an ordinary group, take the occupancy grid at its own gap scale and subdivide each of its cells into $m^d$ cubes, where $m=\lceil A_0 \LT^{1/(2\beta)}\rceil$. For the top group, start with the entire domain as one cell and use the same subdivision. In either case, if $J$ coarse cells contain the $N$ queries of the group, then
\begin{equation}
 \sum_{\rm group}v_t^2\le C\bigl[Jm^d \LT+N\delta^\beta m^{-2\beta}\bigr].
 \label{al:group}
\end{equation}
The first term counts the nonempty fine cubes, and the second term uses $r\le\sqrt{\delta}/m$ in Lemma~\ref{al:projection}. For every ordinary group, the queries lie in $\Nopt_{2\delta}$, so that $J\le J_\delta(h)$, and for the top group $J\le1$.

\paragraph{Step 4: Absorption into the gaps.}
Since $\delta^\beta\le\delta^2$, choosing the fixed constant $A_0$ sufficiently large bounds the contribution of the second term of \eqref{al:group} to \eqref{al:young} by $\epsilon\delta N$. The two terms that involve $\delta N$ thus contribute at most $2\epsilon\sum_{\rm group}g_t$, because $\delta\le g_t$ in every round of the group. Summing the contributions of the first term of \eqref{al:group} over the groups uses $\E J=O(1)$ and $\sum_{\rm groups}\delta^{-1}\le 1+2/\delta_*$. Combining the resulting bound with \eqref{al:bonus}, \eqref{al:near}, and Step~2 gives, before the gaps are absorbed,
\[
 \BR_T\le C\sqrt{\LT M_T}
   +2\epsilon\,\BR_T
   +C T^\rho \LT^{2+d/(2\beta)}+C.
\]
Since $\BR_T$ is finite and $2\epsilon=1/8$, the term $2\epsilon\,\BR_T$ can be absorbed into the left side, which proves \eqref{eq:localbound}. The constant in \eqref{eq:localbound} depends on $d$, the kernel parameters, $\lambda$, $\beta$, $\rho$, and the constants $A$, $C_0$, and $C_1$ of Definition~\ref{def:conditions}, but not on $T$. For fixed parameters, $T^\rho \LT^{2+d/(2\beta)}=o(\sqrt T)$.

The partition into gap groups is applied to the right side of the unconditional inequality \eqref{al:bonus}. The groups may therefore depend on the whole sample path, and no conditional version of the bonus inequality on a group is needed.

\subsection{Proof of Theorem~\ref{thm:gradient-local}}\label{al:gradient-local}
We may assume that $S_T<\infty$. Fix $\beta=5/2$ for the SE kernel and $\beta=2+\frac12\min\{1,\nu-2\}$ for a \Matern{} kernel, so that $2<\beta<3$ and, in the latter case, $\beta<\nu$. Let
\[
 c_\beta=3+\frac{d}{2\beta},\qquad \delta=T^{-1/2}\LT^{c_\beta},\qquad
 h=1/\lceil\delta^{-1/2}\rceil,\qquad c_d=d+10,
\]
and take $T$ so large that $\delta<1$. Then $\sqrt\delta/2\le h\le\sqrt\delta$, and $Th^{2\beta}\le T^{1-\beta/2}\LT^{c_\beta\beta}=o(1)$. In this proof, $C$ denotes constants that may depend on $d$, the kernel parameters, $\lambda$, $\beta$, and the constants of Definition~\ref{def:conditions}.

Let $I=\{t\le T:g_t<\delta\}$ be the set of rounds with small gaps. As in Section~\ref{sec:occupancy}, a cell of the occupancy grid of side $h$ is occupied if its closure intersects $\Nopt_{2\delta}$. The queries of the rounds in $I$ lie in occupied cells, and the argument of Step~1 of Appendix~\ref{al:summation} with the present gap scale gives
\begin{equation}\label{al:gradient-near-variance}
 \E\sum_{t\in I}v_t^2\le C\bigl(\LT\,\E J_\delta(h)+Th^{2\beta}\bigr)\le C\LT.
\end{equation}
Steps~2--4 of Appendix~\ref{al:summation} apply to every gap scale in $(0,1)$ in place of $\delta_*$. For the present choice, they give
\begin{equation}\label{al:gradient-far}
 \E\sum_{t\notin I}Q_tv_t\le \tfrac18\BR_T+C(1+\delta^{-1})\LT^{2+d/(2\beta)}+C
 \le \tfrac18\BR_T+C\sqrt T .
\end{equation}
It remains to bound the exploration bonuses of the rounds in $I$. Steps~1 and~2 remove two kinds of rounds whose contribution is negligible, and Steps~3--5 treat the retained rounds.

\paragraph{Step 1: Boundary coordinates.}
Fix a cell $B$ of the grid. As in Step~2 of Appendix~\ref{al:occupancy}, let $F$ be the set of the coordinates in which $B$ belongs to neither the first nor the last layer of the grid. We call the coordinates in $F$ the \emph{interior coordinates} of $B$ and the remaining ones its \emph{boundary coordinates}. The \emph{anchor} $z_B$ of $B$ agrees with the center of $B$ in the interior coordinates and with the nearest face of $\X$, that is, with $0$ or $1$, in the boundary coordinates. Recall that $\Gamma=\sup_{x\in\X}\|\nabla^2 f(x)\|_{\mathrm{op}}$. By the regularity argument of Appendix~\ref{al:occupancy} and Gaussian concentration for the finitely many signed entries of the Hessian, there exists $\bar\Gamma=C_*\sqrt{\LT}$ with $\Prob(\Gamma>\bar\Gamma)\le CT^{-d-5}$. If $B$ is occupied and $\Gamma\le\bar\Gamma$, the two feasible steps of length $h$ along each interior coordinate give
\begin{equation}\label{al:gradient-interior}
  |\partial_i f(z_B)|\le C h(1+\bar\Gamma),\qquad i\in F ,
\end{equation}
as in \eqref{al:gradient}, since $z_B$ is at distance at most $\sqrt d\,h$ from every point of $B$.

Let $\tau=\LT^{-c_d}$. We call an occupied cell \emph{exceptional} if $\Gamma>\bar\Gamma$ or if $|\partial_i f(z_B)|\le\tau$ for one of its boundary coordinates $i$. For each boundary coordinate $i$, the joint Gaussian density of $(\partial_k f(z_B):k\in F\cup\{i\})$ is uniformly bounded by the nondegeneracy of the prior gradient. The probability that $\Gamma\le\bar\Gamma$, that $B$ is occupied, and that $|\partial_if(z_B)|\le\tau$ is therefore at most $C[h(1+\bar\Gamma)]^{|F|}\tau$. There are $O(h^{-|F|})$ cells for each set $F$, including $O(1)$ cells for $F=\emptyset$. If $F$ contains all coordinates, only the event $\{\Gamma>\bar\Gamma\}$ can make a cell exceptional. The number $J_{\mathrm{ex}}$ of exceptional cells thus satisfies
\[
  \E J_{\mathrm{ex}}\le C(1+\bar\Gamma)^d\tau + Ch^{-d}T^{-d-5}.
\]
Let $I_{\mathrm{ex}}$ be the set of the rounds in $I$ whose queries lie in exceptional cells. Lemma~\ref{al:projection} gives
$\E\sum_{t\in I_{\mathrm{ex}}}v_t^2\le C[\LT\,\E J_{\mathrm{ex}}+Th^{2\beta}]\le C$.
Since $\E\sum_{t\le T}Q_t^2\le TS_T^2$ by Jensen's inequality, the Cauchy--Schwarz inequality bounds the expected exploration bonus of these rounds by $C\sqrt T\,S_T$.

In every other occupied cell, the derivative along each boundary coordinate keeps its sign and has a magnitude of at least $\tau/2$ on the coordinate segments within distance $(\sqrt d+1)h$ of $z_B$, because $\bar\Gamma h=o(\tau)$. Consider a point of the cell with a gap below $\delta$. If this derivative pointed into the domain, a feasible inward step of length $h$ would increase the objective by at least $h\tau/2>\delta$, which is impossible. It therefore points toward the face, and moving to the face increases the objective by at least $\tau/2$ times the distance to the face. Thus every query $x$ of a round in $I\setminus I_{\mathrm{ex}}$ satisfies
\begin{equation}\label{al:gradient-slab}
 |x_i-(z_B)_i|\le 2\delta/\tau \qquad(i\notin F).
\end{equation}

\paragraph{Step 2: Posterior uncertainty of the derivatives along the interior coordinates.}
Let $\bar\sigma=h\LT^{c_d}$. For a round $t$, let $B$ be the cell that contains $X_t$, and let $\mathcal E_t$ be the event that, given $H_{t-1}$, the posterior standard deviation of $\partial_i f(z_B)$ exceeds $\bar\sigma$ for some interior coordinate $i$ of $B$. On this event, choose the smallest such $i$. Given $H_{t-1}$ and the fresh random seed of the acquisition function, the query, its cell, the anchor, and the index $i$ are fixed. The seed is conditionally independent of the objective, so that $\partial_if(z_B)$ retains its Gaussian posterior law, whose density is at most $1/(\bar\sigma\sqrt{2\pi})$ whatever the posterior mean. By \eqref{al:gradient-interior}, a query with a gap below $\delta$ forces $|\partial_if(z_B)|\le Ch(1+\bar\Gamma)$ unless $\Gamma>\bar\Gamma$. Hence
\[
 \Prob(t\in I,\ \mathcal E_t)\le C h(1+\bar\Gamma)/\bar\sigma + \Prob(\Gamma>\bar\Gamma)
 \le C \LT^{1/2-c_d}=:p_T .
\]
The Cauchy--Schwarz inequality, applied in each round and then to the sum over the rounds, gives
$\E\sum_{t\in I}Q_t^2\mathbf 1_{\mathcal E_t}\le p_T^{1/2}\sum_{t\le T}(\E Q_t^4)^{1/2}\le TS_T^2\, p_T^{1/2}$.
Together with \eqref{al:gradient-near-variance}, this bounds the expected exploration bonus of the rounds in $I$ on which $\mathcal E_t$ occurs by $C\sqrt T\,S_T\LT^{1/2}p_T^{1/4}\le C\sqrt T\,S_T$.

\paragraph{Step 3: A reference history for each cell.}
Let $I'$ be the set of the \emph{retained rounds}, that is, of the rounds in $I\setminus I_{\mathrm{ex}}$ on which $\mathcal E_t$ does not occur. Fix a cell $B$ that is not exceptional and contains the query of at least one retained round. Its \emph{reference history} is the earliest history before a query at which the posterior standard deviations of the derivatives at $z_B$ along all interior coordinates are at most $\bar\sigma$. For $F=\emptyset$, it is the empty history. Posterior variances of linear functionals do not increase when observations are added, so that the reference history precedes every retained round of the cell. The comparisons below are deterministic statements about the realized queries. As in Lemma~\ref{al:projection}, we may therefore select the retained rounds with knowledge of the whole sample path and discard all other observations after the reference history.

Let $\tilde\psi$ be a real feature map of the posterior covariance at the reference history. It is obtained by applying the posterior contraction of Appendix~\ref{aw:cov} to a prior feature map. The norms of its first and second derivatives are bounded by the corresponding prior standard deviations, and the norms of its first derivatives at $z_B$ along the interior coordinates are at most $\bar\sigma$. The second-order Taylor polynomial of $\tilde\psi$ about $z_B$ takes values in a subspace of dimension at most $\binom{d+2}{2}$ and differs from $\tilde\psi(x)$ by at most $Ch^\beta$ in norm throughout the cell. This follows by applying the contraction to the spectral Taylor approximation in Lemma~\ref{al:projection}, in its real sine and cosine representation, where the derivatives of the features are taken in mean square. At the query $x$ of a retained round, the first-order terms along the interior coordinates are bounded by $Ch\bar\sigma$, those along the boundary coordinates by $C\delta/\tau$ by \eqref{al:gradient-slab}, and the quadratic terms by $Ch^2$. Hence
\begin{equation}\label{al:gradient-feature-variation}
 \|\tilde\psi(x)-\tilde\psi(z_B)\|\le C(h\bar\sigma+\delta/\tau+h^2+h^\beta)\le \varsigma,
 \qquad \varsigma=C'\delta \LT^{c_d} .
\end{equation}
In particular, $\log(1+T\varsigma^2)=O(\DT)$.

\paragraph{Step 4: The common level and the spatial variation.}
List the queries of the retained rounds in the cell as $x_1,\ldots,x_N$ in chronological order. Let $a_j$ be the posterior variance at $x_j$ that the Gaussian update gives from the reference history and the queries $x_1,\ldots,x_{j-1}$ alone. Since discarding observations only increases posterior variances, the posterior variance $v_t^2$ in the corresponding round satisfies $v_t^2\le a_j\le1$. Let $K_B=(\langle\tilde\psi(x_i),\tilde\psi(x_j)\rangle)_{i,j\le N}$. We construct a decomposition
\[
  a_j=a_j^{\mathrm c}+a_j^{\mathrm s},\qquad 0\le a_j^{\mathrm c}\le\frac{C}{1+j},\qquad a_j^{\mathrm s}\ge0,\qquad \sum_{j\le N}a_j^{\mathrm s}\le C\DT ,
\]
in which $a_j^{\mathrm c}$ accounts for the common level of the objective on the cell and $a_j^{\mathrm s}$ for its spatial variation.

We first record a determinant estimate. Suppose that the feature vectors at $N\le T$ sites have norms of at most $C\varsigma$ and admit an approximation of fixed rank with a uniform error of $Ch^\beta$. Then their Gram matrix $K$ satisfies
\[
 \log\det(I+K/\lambda)
 \le C\log\bigl(1+CN(\varsigma+h^\beta)^2\bigr)+CNh^{2\beta}\le C \DT .
\]
Indeed, $K$ is bounded in the positive semidefinite order by twice the sum of the Gram matrices of the approximations and of the residuals. We apply the rank bound to the former and the trace bound to the latter, using $\log\det(I+K_1+K_2)\le\log\det(I+K_1)+\log\det(I+K_2)$ for positive semidefinite matrices $K_1$ and $K_2$. This inequality follows by factoring out $I+K_1$ and using $K_2^{1/2}(I+K_1)^{-1}K_2^{1/2}\preceq K_2$. Here $h^\beta\le C\varsigma$ and $Th^{2\beta}=o(1)$.

Let $\sigma_B=\|\tilde\psi(z_B)\|$, which is the posterior standard deviation at the anchor given the reference history. If $\sigma_B\le2\varsigma$, all feature vectors $\tilde\psi(x_j)$ have norms of at most $3\varsigma$ by \eqref{al:gradient-feature-variation}, and their Taylor polynomials provide the required approximation. Since $\sum_j\log(1+a_j/\lambda)=\log\det(I+K_B/\lambda)$ and $a_j\le1$, we obtain $\sum_j a_j\le C\DT$ and take $a_j^{\mathrm c}=0$.

If $\sigma_B>2\varsigma$, let $\bar\psi_B=\tilde\psi(z_B)/\sigma_B$ and $\alpha_j=\langle\tilde\psi(x_j),\bar\psi_B\rangle$. Then $\sigma_B/2\le\alpha_j\le3\sigma_B/2$. Projecting the feature vectors orthogonally onto the complement of $\bar\psi_B$ gives a Gram matrix $K_\perp$ with $K_B=\alpha\alpha^\top+K_\perp$, where $\alpha=(\alpha_1,\ldots,\alpha_N)^\top$. The projected feature vectors have norms of at most $\varsigma$, since the projection of $\tilde\psi(z_B)$ vanishes and \eqref{al:gradient-feature-variation} holds, and the projected Taylor polynomials have the same rank and error bounds. The determinant estimate therefore gives $\log\det(I+K_\perp/\lambda)\le C\DT$. Let
\[
 a_j^{\mathrm c}=\frac{\alpha_j^2}{1+\lambda^{-1}\sum_{i<j}\alpha_i^2}.
\]
To see that $a_j^{\mathrm c}\le a_j$, let $\Sigma_j^{-1}=I+\lambda^{-1}\sum_{i<j}\tilde\psi(x_i)\otimes\tilde\psi(x_i)$, so that $a_j=\|\Sigma_j^{1/2}\tilde\psi(x_j)\|^2$. The Cauchy--Schwarz inequality applied to $\langle\Sigma_j^{1/2}\tilde\psi(x_j),\Sigma_j^{-1/2}\bar\psi_B\rangle$ gives $\alpha_j^2\le a_j\langle\bar\psi_B,\Sigma_j^{-1}\bar\psi_B\rangle$, which is the assertion because $\langle\bar\psi_B,\Sigma_j^{-1}\bar\psi_B\rangle=1+\lambda^{-1}\sum_{i<j}\alpha_i^2$. The bounds on the $\alpha_i$ and $\sigma_B\le1$ show that $a_j^{\mathrm c}\le C/(1+j)$. Telescoping yields $\sum_j\log(1+a_j^{\mathrm c}/\lambda)=\log(1+\lambda^{-1}\sum_j\alpha_j^2)$, and the determinant inequality above gives
\[
 \sum_{j\le N}\left[\log(1+a_j/\lambda)-\log(1+a_j^{\mathrm c}/\lambda)\right]
 \le \log\det(I+K_\perp/\lambda)\le C\DT .
\]
The derivative of $v\mapsto\log(1+v/\lambda)$ is at least $1/(1+\lambda)$ on $[0,1]$, which proves the bound on $\sum_j a_j^{\mathrm s}$ with $a_j^{\mathrm s}=a_j-a_j^{\mathrm c}$.

\paragraph{Step 5: Summation.}
For a retained round $t$, let $a_t^{\mathrm c}$ and $a_t^{\mathrm s}$ denote the two parts of the decomposition of Step~4 at the cell and the position of its query, so that $v_t\le\sqrt{a_t^{\mathrm s}}+\sqrt{a_t^{\mathrm c}}$. Step~4 and Proposition~\ref{prop:occupancy} give $\E\sum_{t\in I'}a_t^{\mathrm s}\le C\DT\,\E J_\delta(h)\le C\DT$, and the Cauchy--Schwarz inequality gives
\[
 \E\sum_{t\in I'}Q_t\sqrt{a_t^{\mathrm s}}\le C\sqrt{T\DT}\,S_T .
\]
In each cell with $N$ retained rounds, $\sum_{j\le N}(a_j^{\mathrm c})^{2/3}\le C N^{1/3}$. Thus $\E\sum_{t\in I'}(a_t^{\mathrm c})^{2/3}\le C T^{1/3}\,\E J_\delta(h)\le CT^{1/3}$, and H\"older's inequality with the exponents $4$ and $4/3$ gives
\[
 \E\sum_{t\in I'} Q_t\sqrt{a_t^{\mathrm c}}
 \le (TS_T^4)^{1/4}
      \Bigl(\E\sum_{t\in I'}(a_t^{\mathrm c})^{2/3}\Bigr)^{3/4}
 \le C\sqrt T\, S_T .
\]
Combining these two bounds with those of Steps~1 and~2 and with \eqref{al:gradient-far} in \eqref{al:bonus}, and absorbing the term $\BR_T/8$ into the left side, gives $\BR_T\le C\sqrt T(1+S_T\sqrt{\DT})$ for all sufficiently large $T$. For the finitely many remaining horizons, the regret of each round is at most the expected range of $f$, so that the bound holds for all $T\ge1$ after an increase of the constant.

\section{Proof of Theorem~\ref{thm:lower}}
\label{ab:section}

This appendix proves Theorem~\ref{thm:lower} under the same prior as the upper bounds of Theorem~\ref{thm:gradient-local}. The proof is written for the SE kernel and for \Matern{} kernels with $\nu>2$ simultaneously, and the second case gives the lower bound in Proposition~\ref{prop:matern}. The two translated objectives follow the binary testing construction of \citet{scarlett2018} and its multidimensional form in \citet[Proposition~1]{shekhar2021}. The argument below identifies an event of fixed positive prior probability on which the required growth and curvature constants are uniform.

Let $\mathcal D=[-1,2]^d$, fix $z=(1/2,\ldots,1/2)$, and let $g$ be a stationary GP with kernel $k$ on $\mathcal D$. Both the SE kernel and a \Matern{} kernel with $\nu>2$ admit a version of $g$ with twice continuously differentiable sample paths. For the latter, choose $0<\theta<\min\{1,\nu-2\}$. The spectral moment of order $2(2+\theta)$ is finite, which bounds the canonical distance of each mean-square second derivative by $C\|x-y\|^\theta$. Gaussian moment bounds give continuous versions of these derivatives, and integration along coordinate segments identifies them as the derivatives of the sample paths, as in Step~1 of Appendix~\ref{al:occupancy}. All probability statements below refer to this version.

\paragraph{Step 1: A well-separated maximizer with positive prior probability.}
The kernel section $k_z(x)=k(x,z)$ has a unique maximizer at $z$. Indeed, $k(z,z)-k(x,z)$ is the integral of $1-\cos(\omega\cdot(x-z))$ against an everywhere positive spectral density. The matrix $-\nabla^2 k_z(z)=\int\omega\omega^\top S(\omega)\,d\omega$ is positive definite. Choose $r<1/4$ such that $k_z$ is uniformly strongly concave on the ball $B(z,r)$. Compactness gives a positive separation in value between $z$ and $\mathcal D\setminus B(z,r/4)$. These strict inequalities are stable for every $g$ in the event
\[
 \mathcal E=\{\|g-k_z\|_{C^2(\mathcal D)}<\epsilon\}
\]
for a sufficiently small fixed $\epsilon>0$. More precisely, there are constants $m>0$ and $M<\infty$ such that every $g\in\mathcal E$ has a unique maximizer $z_g\in B(z,r/4)$, satisfies $\sup_{\mathcal D}\|\nabla^2g\|_{\mathrm{op}}\le M$, and
\begin{equation}
 g(z_g)-g(y)\ge m\|y-z_g\|^2\qquad(y\in\mathcal D).
 \label{ab:growth}
\end{equation}
For $y\in B(z,r)$, this follows by integrating the negative definite Hessian along the segment from $z_g$ to $y$. Outside $B(z,r)$, it follows from the strict global separation and the finite diameter of $\mathcal D$.

To verify that $p_0:=\Prob(\mathcal E)>0$, regress $g$ on $g(z)$. Since $k(z,z)=1$, we have $g=k_z\,g(z)+U$, where $U$ is a centered Gaussian random element of $C^2(\mathcal D)$ that is independent of $g(z)$. Every ball around zero has positive probability under the law of $U$. To see this, fix a radius $\epsilon'>0$. Since $C^2(\mathcal D)$ is separable, some ball of radius $\epsilon'/2$ has positive probability under the law of $U$. Two independent copies $U$ and $U'$ fall in that ball together with positive probability, in which case $\|(U-U')/\sqrt{2}\|_{C^2}<\epsilon'$. Since $(U-U')/\sqrt{2}$ has the same law as $U$, it follows that $\Prob(\|U\|_{C^2}<\epsilon')>0$. Taking $g(z)$ sufficiently close to one and $\|U\|_{C^2}$ sufficiently small proves the assertion.

\paragraph{Step 2: Two experiments with identical marginal priors.}
Let $e_1$ be the first coordinate direction, and set $\vartheta=c_0T^{-1/4}$ for a small constant $c_0>0$ that is chosen below. Define
\[
 f_+(x)=g(x+\vartheta e_1),\qquad f_-(x)=g(x-\vartheta e_1),\qquad x\in\X .
\]
By stationarity, each of the two translated functions, marginalized over $g$, has exactly the prior of Assumption~\ref{ass:model} on $\X$. Choose $c_0$ so small that all arguments lie in $\mathcal D$ and that, on $\mathcal E$, the two maximizers $x_+^\star=z_g-\vartheta e_1$ and $x_-^\star=z_g+\vartheta e_1$ lie in $\X$.

Fix any $g\in\mathcal E$. Let $P_\pm$ be the laws of the observations, the queries, and the internal randomness when the same acquisition function is applied to the objective $f_\pm$, and let
\[
  R_\pm(g)=\E_\pm\sum_{t=1}^T\bigl[f_\pm(x_\pm^\star)-f_\pm(X_t)\bigr].
\]
The conditional laws of the query given the history coincide under $P_+$ and $P_-$. The chain rule for Gaussian likelihoods thus gives
\[
 \operatorname{KL}(P_+\Vert P_-)
   =\frac{1}{2\lambda}\,
          \E_+\sum_{t=1}^T\bigl(f_+(X_t)-f_-(X_t)\bigr)^2.
\]
For any $x\in\X$, integrate the directional derivative of $g$ along the segment from $x-\vartheta e_1$ to $x+\vartheta e_1$. The gradient of $g$ vanishes at $z_g$ and is $M$-Lipschitz on $\mathcal D$. Consequently,
\[
 |f_+(x)-f_-(x)|
 \le 2M\vartheta\bigl(\|x-x_+^\star\|+2\vartheta\bigr).
\]
By \eqref{ab:growth}, there is a constant $C$ that does not depend on the sample path, the acquisition function, and $T$ such that
\begin{equation}
 \operatorname{KL}(P_+\Vert P_-)
 \le C\bigl[\vartheta^2 R_+(g)+T \vartheta^4\bigr].
 \label{ab:kl}
\end{equation}

\paragraph{Step 3: Testing and averaging over the prior.}
If $R_+(g)\ge\sqrt T$, then $R_+(g)+R_-(g)\ge\sqrt T$. Otherwise, the right side of \eqref{ab:kl} is at most $C(c_0^2+c_0^4)$. Choose $c_0$ such that this is at most $1/2$. Pinsker's inequality then bounds the total variation distance between $P_+$ and $P_-$ by $1/2$. In every round, the two probabilities of a query on the wrong side of the midpoint therefore satisfy
\[
 P_+(X_{t,1}\ge z_{g,1})+P_-(X_{t,1}<z_{g,1})\ge 1/2.
\]
On the corresponding events, the query is at a distance of at least $\vartheta$ from the respective maximizer. The quadratic growth bound \eqref{ab:growth} therefore gives $R_+(g)+R_-(g)\ge mT\vartheta^2/2=(mc_0^2/2)\sqrt T$. In both cases, $R_+(g)+R_-(g)\ge\min\{1,mc_0^2/2\}\sqrt T$ for every $g\in\mathcal E$. On the complement of $\mathcal E$, where $R_\pm(g)$ is defined with the actual maximum of $f_\pm$ on $\X$, the regret is nonnegative. Finally, since both marginal priors coincide with the prior of Assumption~\ref{ass:model},
\[
 2\,\BR_T=\E\bigl[R_+(g)+R_-(g)\bigr]
        \ge p_0\min\{1,mc_0^2/2\}\sqrt T .
\]
All constants depend only on the kernel, the dimension, the domain, and the noise variance. This proves Theorem~\ref{thm:lower}.

\clearpage

\section{Details of the Experiments}\label{app:exp}

This appendix describes the experiments of Section~\ref{sec:exp} in detail and reports the results at the horizon, including the dependence of \PW{} on its multiplier.

\subsection{Objectives, Candidate Sets, and Observations}\label{app:exp-setup}
Table~\ref{tab:exp-design} lists the candidate sets and the horizons. The candidate set $\X_d$ is fixed for each dimension. The prior is the zero-mean GP with the SE kernel $k(x,y)=\exp\{-\|x-y\|^2/(2\ell^2)\}$ and $\ell=0.2$. Each objective is one joint draw of this GP on $\X_d$, obtained from a Cholesky factor of the prior covariance matrix. We use $128$ independent objectives per dimension and discard none of them.

\begin{table}[H]\centering\small
\caption{Candidate sets, initial queries, and horizons of the experiments. The horizon includes the initial queries.}\label{tab:exp-design}
\begin{tabular}{@{}clrrr@{}}\toprule
$d$ & Candidate set $\X_d$ & $|\X_d|$ & Initial queries & Horizon $T$\\\midrule
$4$ & Regular grid with six equally spaced points per coordinate & $1{,}296$ & $8$ & $384$\\
$6$ & First $1{,}536$ points of a scrambled Sobol sequence & $1{,}536$ & $12$ & $512$\\
$8$ & First $2{,}048$ points of a scrambled Sobol sequence & $2{,}048$ & $16$ & $640$\\
$10$ & First $4{,}096$ points of a scrambled Sobol sequence & $4{,}096$ & $20$ & $768$\\\bottomrule
\end{tabular}
\end{table}

The initial queries of an objective are obtained from a randomized Latin hypercube design with $2d$ points, each of which is replaced by the nearest candidate point that has not been selected before. They are shared by all acquisition functions and count toward the horizon and the regret. In round $t$, the observation is $Y_t=f(X_t)+\varepsilon_t$ with $\varepsilon_t\sim N(0,0.01)$, and the noise variable of round $t$ is the same for all acquisition functions. A point may be queried repeatedly, with fresh noise in every round. Every acquisition function is computed from the exact posterior on $\X_d$ given its own observations, with the true kernel and noise variance, and it is optimized over the whole candidate set, where ties are resolved in favor of the smallest index. The round index $t$ counts the initial queries, so that the first round in which an acquisition function selects the query is $t=2d+1$.

\subsection{Acquisition Functions}\label{app:exp-policies}
Seven of the nine acquisition functions are of the UCB type and query a maximizer of $\mu_{t-1}(x)+Q_t\,\sigma_{t-1}(x)$ over $\X_d$. Table~\ref{tab:exp-policies} lists their exploration coefficients. All random quantities are drawn once per round. For \PW{}, the posterior error $G_t$ is one joint draw on $\X_d$, so that Algorithm~\ref{alg:pw} is implemented without approximation. The coefficient of classical GP-UCB is that of \citet[Theorem~1]{srinivas2010gaussian}, the coefficient of IRGP-UCB is that of \citet{takeno2023randomized}, and the three practical schedules are those of the experiments of \citet[Section~5.2]{takeno2025regret}.

\begin{table}[H]\centering\small
\caption{Exploration coefficients of the UCB-type acquisition functions in the experiments. Here $N=|\X_d|$, $E_t$ is a unit exponential random variable, $G_t$ is a draw of the posterior error on $\X_d$, and the gamma distribution is parametrized by its shape and scale.}\label{tab:exp-policies}
\begin{tabular}{@{}ll@{}}\toprule
Acquisition function & Exploration coefficient $Q_t$\\\midrule
\PW{} with the multiplier $c$ & $c\,W_t$ with $W_t=\bigl(\max_{x\in\X_d}G_t(x)/\sigma_{t-1}(x)\bigr)_+$\\
Fixed UCB & $1$\\
GP-UCB & $\sqrt{2\log\bigl(N\pi^2t^2/(6\eta)\bigr)}$ with $\eta=0.1$\\
IRGP-UCB & $\sqrt{2\log(N/2)+2E_t}$\\
GP-UCB-Practical & $\sqrt{0.2\,d\log(2t)}$\\
IRGP-UCB-Practical & $\sqrt{d/2+2E_t}$\\
RGP-UCB & $\sqrt{Z_t}$ with $Z_t\sim\mathrm{Gamma}(0.2\,d\log(2t),1)$\\\bottomrule
\end{tabular}
\end{table}

The two remaining acquisition functions select their queries through a target value. GP-EST \citep{wang2016est} computes the expected maximum $\hat m$ of independent Gaussian random variables with the posterior means and variances at the candidate points by numerical quadrature and queries a minimizer of $(\hat m-\mu_{t-1}(x))/\sigma_{t-1}(x)$. PIMS \citep{takeno2024pims} draws a joint posterior sample of the objective on $\X_d$, takes its maximum $V_t$, and queries a minimizer of $(V_t-\mu_{t-1}(x))/\sigma_{t-1}(x)$.

\subsection{Evaluation and Results at the Horizon}\label{app:exp-results}
The cumulative regret is computed from the values of the objective at the queries and not from the noisy observations. Each curve in Figure~\ref{fig:se-prior} is the mean over the $128$ objectives of the dimension, and the bands and error bars are the intervals $\bar R\pm t_{0.975,127}\,s/\sqrt{128}$, where $\bar R$ and $s$ are the sample mean and the sample standard deviation of the cumulative regret. These intervals describe the uncertainty of each mean separately. Table~\ref{tab:endpoints} reports the means and standard errors at the horizon.

\begin{table}[H]\centering\small
\caption{Mean cumulative regret at the horizon over $128$ objectives, with standard errors in parentheses. The first nine rows are the acquisition functions of Figure~\ref{fig:se-prior}, and the lowest mean among them is in bold. The last row is \PW{} with the full posterior width.}\label{tab:endpoints}
\begin{tabular}{@{}lrrrr@{}}\toprule
Acquisition function & $d=4$ & $d=6$ & $d=8$ & $d=10$\\\midrule
\PW{}, $c=0.6$ & \textbf{223.4} ($12.8$) & \textbf{417.6} ($20.3$) & \textbf{701.8} ($28.7$) & \textbf{987.7} ($34.8$) \\
Fixed UCB, coefficient $1$ & $416.2$ ($17.9$) & $740.5$ ($24.7$) & $965.2$ ($35.2$) & $1{,}373.9$ ($38.1$) \\
GP-UCB & $1{,}060.9$ ($11.0$) & $1{,}571.2$ ($15.0$) & $2{,}116.9$ ($19.1$) & $2{,}700.2$ ($22.2$) \\
IRGP-UCB & $649.4$ ($9.6$) & $1{,}427.6$ ($14.6$) & $2{,}055.1$ ($20.2$) & $2{,}634.0$ ($24.8$) \\
GP-UCB-Practical & $242.1$ ($13.9$) & $623.2$ ($29.9$) & $1{,}636.0$ ($47.1$) & $2{,}478.7$ ($46.7$) \\
IRGP-UCB-Practical & $246.5$ ($11.7$) & $503.9$ ($20.1$) & $864.2$ ($34.5$) & $1{,}284.1$ ($44.3$) \\
RGP-UCB & $264.9$ ($11.3$) & $729.4$ ($20.1$) & $1{,}503.2$ ($29.9$) & $2{,}317.1$ ($33.0$) \\
GP-EST & $328.5$ ($9.7$) & $1{,}106.1$ ($25.1$) & $1{,}961.3$ ($26.2$) & $2{,}574.6$ ($33.9$) \\
PIMS & $303.4$ ($9.5$) & $835.3$ ($23.1$) & $1{,}540.5$ ($37.3$) & $2{,}286.6$ ($43.3$) \\\midrule
\PW{}, $c=1$ & $478.4$ ($10.8$) & $1{,}123.3$ ($19.6$) & $1{,}753.4$ ($31.2$) & $2{,}372.2$ ($43.3$) \\
\bottomrule
\end{tabular}
\end{table}

\begin{figure}[H]
\centering
\includegraphics[width=0.85\linewidth]{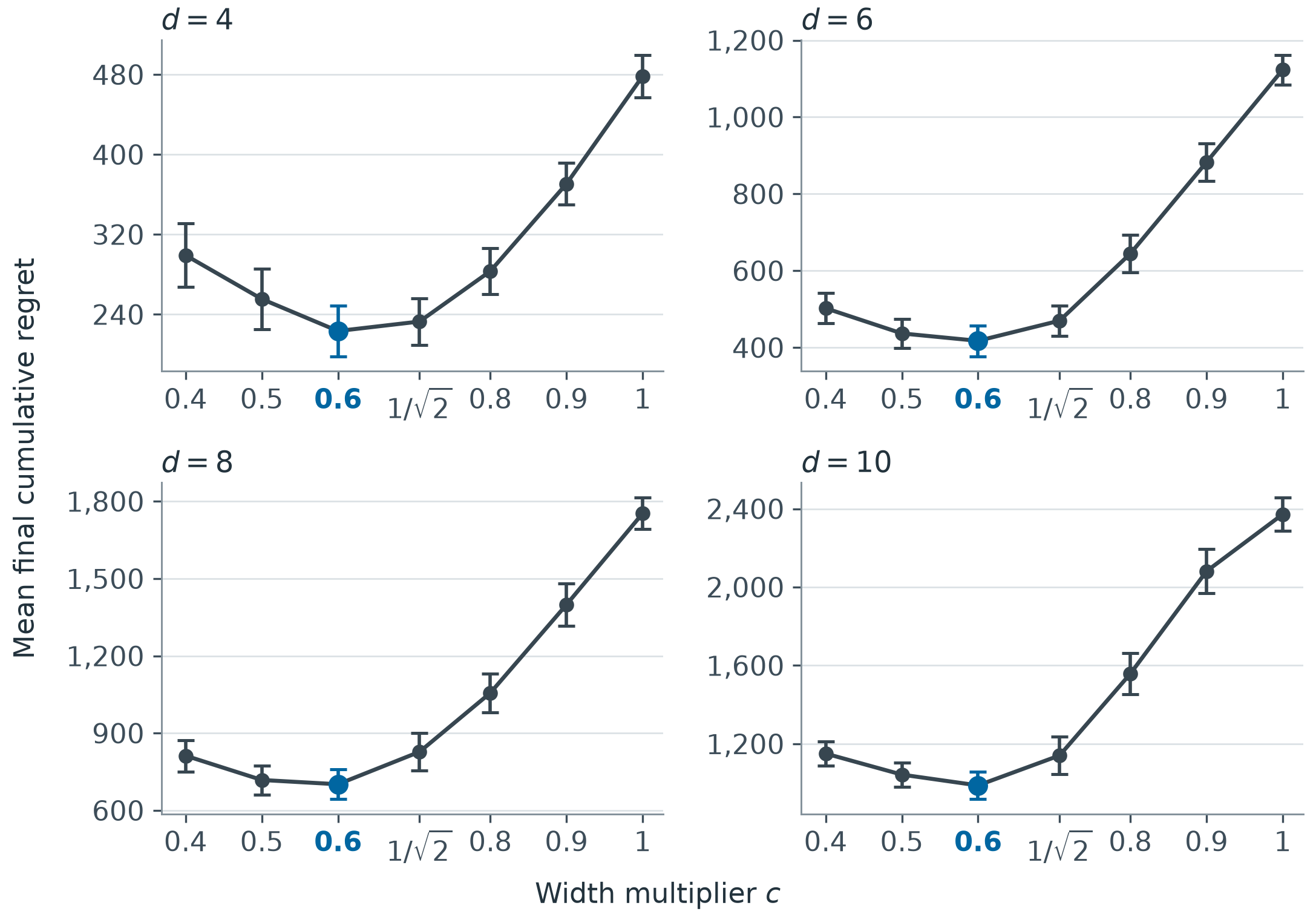}
\caption{Dependence of \PW{} on the multiplier $c$ in the coefficient $cW_t$. Each point is the mean cumulative regret at the horizon over the same $128$ objectives per dimension as in Figure~\ref{fig:se-prior}, and the error bars are pointwise $95\%$ Student $t$ intervals. The multiplier $c=0.6$ of Figure~\ref{fig:se-prior} is marked in blue, and $c=1$ is Algorithm~\ref{alg:pw}.}
\label{fig:pw-scaling}
\end{figure}

Figure~\ref{fig:pw-scaling} shows the dependence of \PW{} on its multiplier. The seven multipliers were run on the same objectives, initial queries, and observation noise as the acquisition functions of Figure~\ref{fig:se-prior}, and they share the random numbers from which the posterior draws are generated. The multiplier $c=0.6$ was chosen from this figure.

\end{document}